%% file: main.tex
\documentclass[11pt]{article}

\usepackage{acl}

\makeatletter
\def\section{\@startsection{section}{1}{\z@}{-1.2ex plus -0.3ex minus -.2ex}%
  {0.8ex plus 0.2ex minus .2ex}{\large\bfseries\raggedright}}
\def\subsection{\@startsection{subsection}{2}{\z@}{-1.1ex plus -0.3ex minus -.2ex}%
  {0.4ex plus .1ex}{\normalsize\bfseries\raggedright}}
\def\subsubsection{\@startsection{subsubsection}{3}{\z@}{-0.9ex plus -0.2ex minus -.1ex}%
  {0.3ex plus .1ex}{\normalsize\bfseries\raggedright}}
\makeatother

\usepackage{times}
\usepackage{latexsym}
\usepackage[T1]{fontenc}
\usepackage[utf8]{inputenc}
\usepackage{microtype}
\microtypesetup{expansion=alltext,stretch=40,shrink=40,step=1}
\usepackage{inconsolata}
\usepackage{graphicx}
\usepackage{booktabs}
\usepackage{multirow}
\usepackage{amsmath}
\usepackage{amssymb}
\usepackage{xcolor}
\usepackage{xspace}
\usepackage{enumitem}
\setlist[itemize]{noitemsep, topsep=2pt, parsep=0pt, partopsep=0pt}
\setlist[enumerate]{noitemsep, topsep=2pt, parsep=0pt, partopsep=0pt}

\input{macros}

\title{Similar but Not Asserted:\\ \benchnameplain, a Benchmark for
Relation Evidence Retrieval}

\author{Eyal Stolov \quad Yoav Goldberg \quad Oren Glickman \\
  Bar-Ilan University \\
  \texttt{stolove@biu.ac.il}, \texttt{yogo@cs.biu.ac.il}, \texttt{oren.glickman@biu.ac.il}}

\begin{document}
\maketitle

\begin{abstract}
High-stakes applications demand retrieving textual evidence for specific relational facts rather than broad topical similarity. However, standard retrieval benchmarks focus on general semantic relevance, masking dense models' inability to filter out superficially similar distractors. To address this gap, we introduce \benchnameplain, a benchmark formalizing \textbf{REL}ation \textbf{EV}idence \textbf{R}etrieval at scale. Instead of relying on broad semantic matching, systems must identify passages that explicitly assert a targeted relational fact between entities. \benchnameplain spans \statNQueries queries over \statNCorpusApprox English Wikipedia paragraphs, producing over \statNJudgedApprox query--passage pairs annotated by a human-validated LLM judge. Evaluating \statNModels competitive retrievers and \statNRerankers rerankers reveals a severe performance ceiling, where the top retriever, ColBERTv2, achieves a Precision@$R$ of only \statBestRPrec, while general retrieval leaderboards fail to predict task performance. Ultimately, \benchnameplain exposes a critical blind spot in current neural search architectures and establishes a benchmark to drive the next generation of relation-aware retrieval engines.
All code, data, and evaluation artifacts are publicly available.\footnote{\scriptsize\begin{tabular}[t]{@{}l@{}}Code: \url{https://github.com/airbagdeer/Relever}\\ Data: \url{https://huggingface.co/datasets/deer2222/RELEVER}\end{tabular}}
\end{abstract}

\input{sections/01_introduction}
\input{sections/02_related_work}
\input{sections/03_task}
\input{sections/04_benchmark}
\input{sections/06_results}
\input{sections/07_analysis}
\input{sections/07b_reranking}
\input{sections/08_conclusion}

\section*{Limitations}
\input{sections/09_limitations}

\section*{Ethics Statement}
\input{sections/10_ethics}

\bibliography{custom}

\newpage
\appendix
\input{sections/99_appendix}

\end{document}

%% file: macros.tex
\newcommand{\benchname}{\textsc{Relever}\xspace}
\newcommand{\benchnameplain}{RELEVER\xspace}



\newcommand{\statNQueries}{1{,}100\xspace}
\newcommand{\statNRelations}{619\xspace}
\newcommand{\statNTypes}{777\xspace}
\newcommand{\statNConstants}{893\xspace}

\newcommand{\statNCorpus}{1{,}080{,}071\xspace}
\newcommand{\statNCorpusApprox}{1.08M\xspace}
\newcommand{\statCandidatesMedian}{1{,}338\xspace}

\newcommand{\statNModels}{18\xspace}
\newcommand{\statNDense}{16\xspace}
\newcommand{\statPoolDepth}{500\xspace}
\newcommand{\statSnapshotDate}{3 June 2026\xspace}

\newcommand{\statNJudged}{2{,}239{,}519\xspace}
\newcommand{\statNJudgedApprox}{2.24M\xspace}
\newcommand{\statNJudgedMain}{2{,}180{,}641\xspace}
\newcommand{\statNJudgedDelta}{58{,}878\xspace}
\newcommand{\statNPositives}{144{,}514\xspace}
\newcommand{\statPosRate}{6.5\%\xspace}
\newcommand{\statNEval}{1{,}029\xspace}
\newcommand{\statNZeroR}{71\xspace}
\newcommand{\statNPRExact}{1{,}007\xspace}
\newcommand{\statNHighR}{61\xspace}
\newcommand{\statNHighRConverged}{39\xspace}
\newcommand{\statNHighRExcluded}{22\xspace}
\newcommand{\statRMedian}{52\xspace}
\newcommand{\statRMean}{140\xspace}
\newcommand{\statRMax}{3{,}176\xspace}

\newcommand{\statNHumanGold}{200\xspace}
\newcommand{\statNHumanGoldTune}{100\xspace}
\newcommand{\statNHumanGoldHeld}{100\xspace}
\newcommand{\statJudgeAgreement}{96.0\%\xspace}
\newcommand{\statJudgeKappa}{0.914\xspace}
\newcommand{\statJudgeAgreementTune}{97.0\%\xspace}
\newcommand{\statJudgeAgreementHeld}{95.0\%\xspace}
\newcommand{\statJudgeKappaHeld}{0.889\xspace}
\newcommand{\statJudgeKappaHeldRound}{0.89\xspace}

\newcommand{\statJudgeRetestAgreement}{94.3\%\xspace}
\newcommand{\statJudgeRetestFleiss}{0.88\xspace}
\newcommand{\statJudgeRetestUnanimous}{91.5\%\xspace}
\newcommand{\statJudgeRetestMajorityGold}{94.5\%\xspace}

\newcommand{\statBestNDCG}{0.375\xspace}
\newcommand{\statBestRPrec}{0.245\xspace}
\newcommand{\statBestMRR}{0.547\xspace}

\newcommand{\statNLowR}{505\xspace}
\newcommand{\statLowRBestNDCG}{0.213\xspace}
\newcommand{\statLowRBestRPrec}{0.156\xspace}
\newcommand{\statLowRMeanNDCG}{0.138\xspace}

\newcommand{\statFpNPairs}{17{,}310\xspace}
\newcommand{\statFpNPerSys}{10{,}290\xspace}

\newcommand{\statFpOverlap}{18.9\%\xspace}

\newcommand{\statFpGoldN}{100\xspace}
\newcommand{\statFpCellAgree}{83.0\%\xspace}
\newcommand{\statFpCellKappa}{0.802\xspace}
\newcommand{\statFpCellKappaRound}{0.8\xspace}
\newcommand{\statFpMeanBitKappa}{0.883\xspace}

\newcommand{\statNRerankers}{10\xspace}

\newcommand{\statRerankFirstStageNDCG}{0.259\xspace}
\newcommand{\statRerankBestPR}{0.292\xspace}
\newcommand{\statRerankBestDelta}{+0.122\xspace}
\newcommand{\statRerankBestNDCG}{0.514\xspace}
\newcommand{\statRerankBestCellPR}{0.355\xspace}
\newcommand{\statRerankBestGainLo}{+0.107\xspace}
\newcommand{\statRerankBestGainHi}{+0.140\xspace}

\newcommand{\statNHumanGoldNeg}{124\xspace}
\newcommand{\statJudgeSens}{92.1\%\xspace}
\newcommand{\statJudgeSpec}{98.4\%\xspace}
\newcommand{\statJudgeFPRLo}{0.4\%\xspace}
\newcommand{\statJudgeFPRHi}{5.7\%\xspace}
\newcommand{\statJudgePoolPrec}{0.80\xspace}
\newcommand{\statNLeakPairs}{ten\xspace}
\newcommand{\statJudgeHeldClean}{95.8\%\xspace}
\newcommand{\statJudgeKappaHeldClean}{0.908\xspace}
\newcommand{\statJudgeAgreementClean}{96.3\%\xspace}
\newcommand{\statJudgeKappaClean}{0.921\xspace}

%% file: sections/01_introduction.tex
\section{Introduction}
\label{sec:intro}

\begin{figure}[t]
  \centering
  \includegraphics[width=\columnwidth]{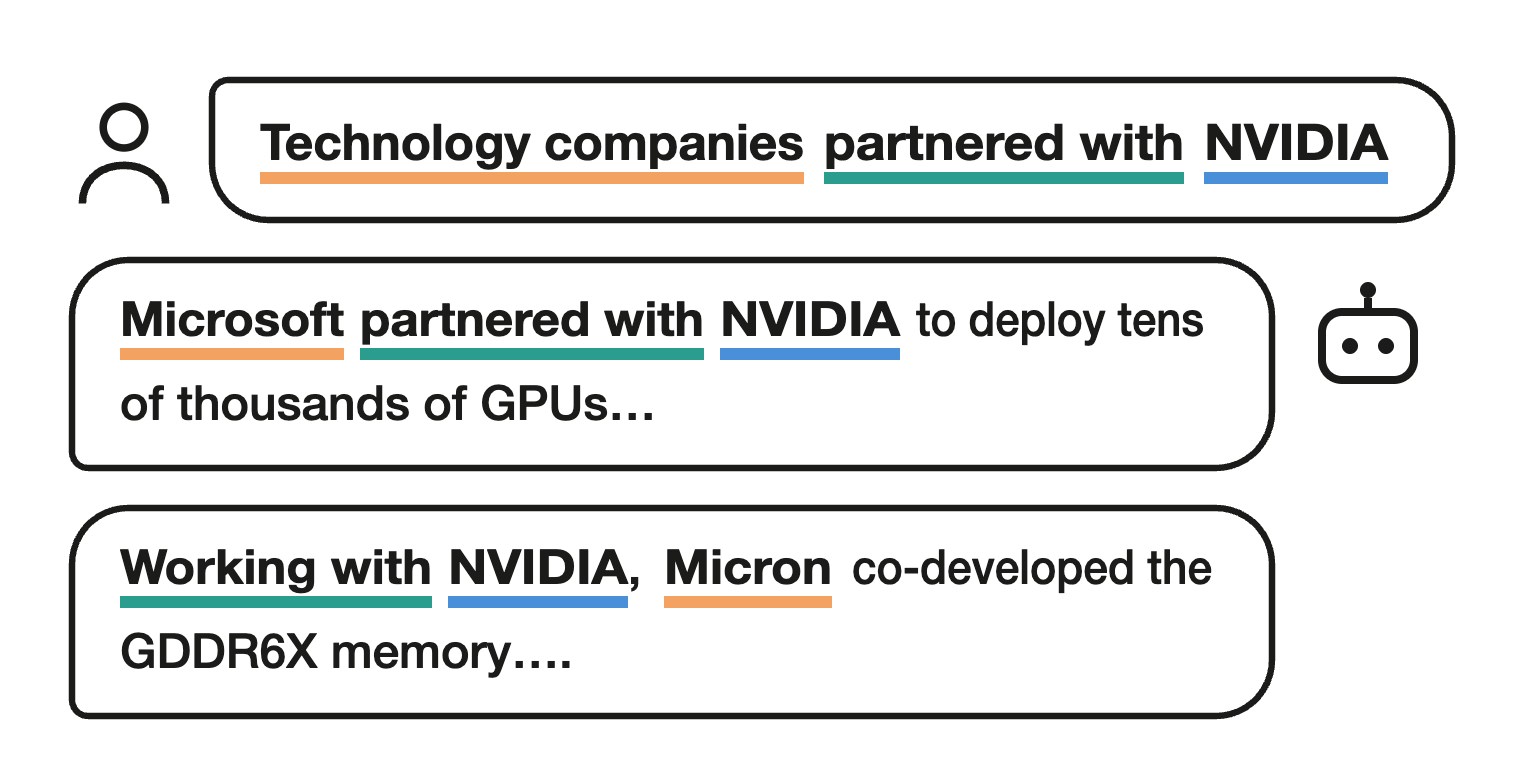}
  \caption{\textbf{Illustration of the relation evidence retrieval task.} Given a dynamic entity type $t$ (\emph{technology company}), a relation $r$ (\emph{partnered with}), and an anchor entity $e$ (\emph{NVIDIA}),  the objective is to retrieve paragraphs asserting $r$ between an instance of $t$ and $e$. Both retrieved examples qualify as positive evidence, with the second demonstrating robustness to paraphrasing.}
  \label{fig:concept}
\end{figure}

Retrieving every statement of a specific relational fact is a requirement
in high-stakes applications such as competitive intelligence, legal
discovery, and biomedical evidence synthesis. In NLP, the same requirement
underpins knowledge-base population (KBP; \citealp{ji2011kbp,surdeanu2012multi}),
automated fact verification \citep{thorne2018fever,jiang2020hover}, and
high-recall information retrieval \citep{roegiest2015totalrecall}. Unlike
topical retrieval, these tasks demand every paragraph that asserts the
target relation while excluding superficially similar statements that do
not.

To illustrate, consider a financial analyst mapping active strategic alliances in the AI sector.
To build a reliable intelligence report, the analyst seeks every paragraph asserting that a \emph{technology company partnered with NVIDIA}.
This search specification anchors on NVIDIA, but leaves the partner company open to any qualifying instance of the dynamic type \emph{technology company}.
Crucially, what the request strictly specifies is the target relation: the system must retrieve explicit evidence of the relation holding, rather than relying on topical co-occurrence. A paragraph stating that a company competes with, is supplied by, or ended a partnership with NVIDIA is not valid evidence, regardless of high lexical overlap.
We call this task \textbf{relation evidence retrieval}: given a dynamic entity type $t$, a relation $r$, and an anchor entity $e$, retrieve all paragraphs asserting $r$ between an instance of $t$ and $e$ (Figure~\ref{fig:concept}).

This task paradigm fundamentally differs from standard retrieval settings. In essence, relation evidence retrieval requires a system to function like a relational database query engine over unstructured text---demanding strict relational filtering rather than soft semantic similarity. Standard evaluation suites like BEIR and MTEB \citep{thakur2021beir,muennighoff2023mteb} primarily measure broad topical relevance. While modern embedding models excel on these benchmarks, high topical performance masks a critical limitation: dense representations frequently fail to verify fine-grained relational evidence. Specifically, a passage may contain the correct entities under a wrong relation (\emph{``Intel competes with NVIDIA''}), the target relation between irrelevant entities (\emph{``Microsoft partnered with OpenAI''}), or merely mention the anchor entity as background (\emph{``NVIDIA designs GPUs and AI accelerators''}). Consequently, mainstream retrievers routinely assign high scores to these topically persuasive distractors, ranking superficial entity co-occurrences above valid relational evidence.

\begin{figure}[t]
  \centering
  \includegraphics[width=\columnwidth]{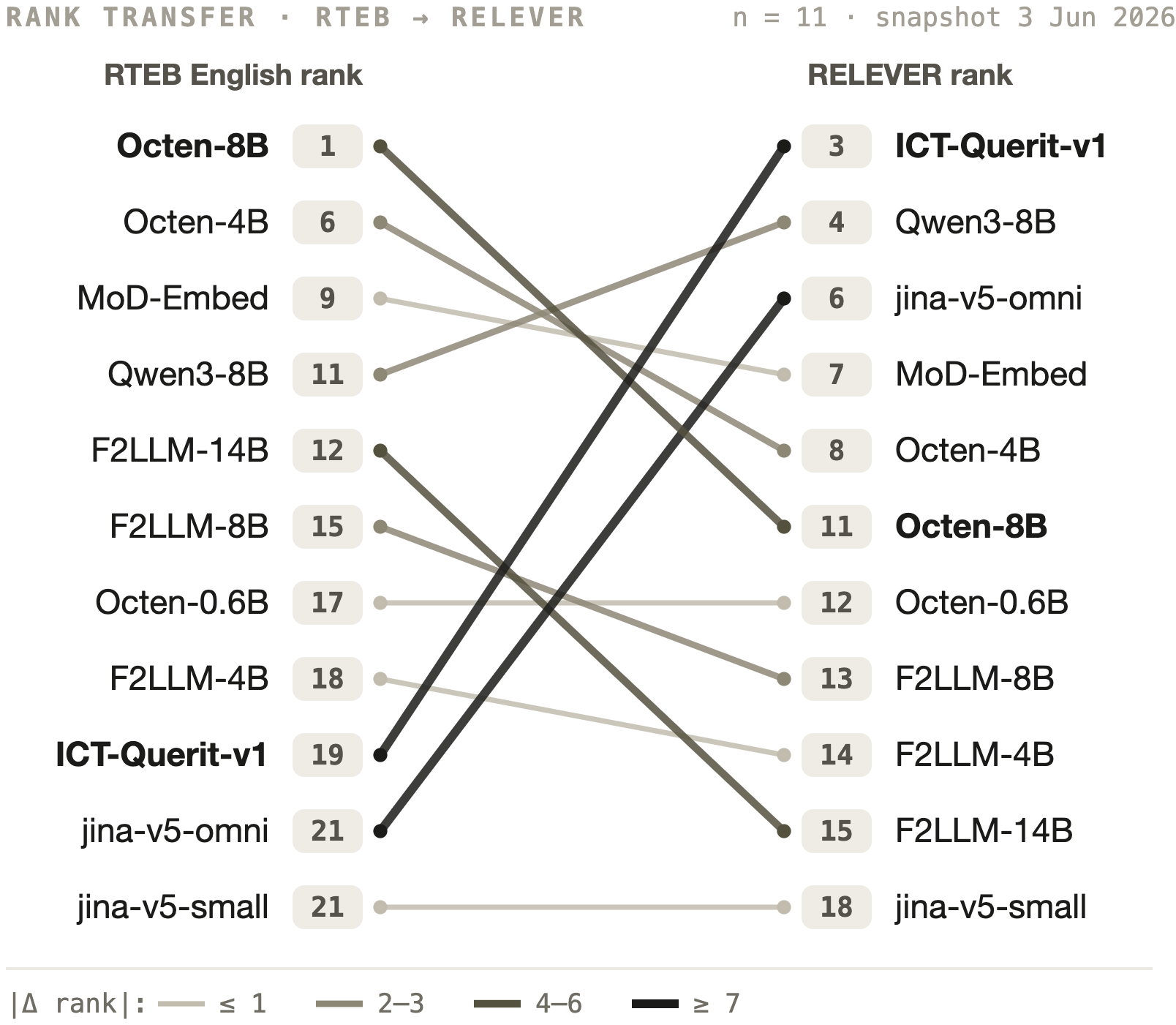}
  \caption{\textbf{\benchname performance does not correlate with RTEB ranking.} Rank transfer to \benchname for the models ranked in the RTEB snapshot (left: rank on RTEB, right: rank among all \statNModels evaluated systems, darker slopes mark larger rank changes). In bold: RTEB's \#1, Octen-8B, falls to task rank 11, while the task's best dense model, ICT-Querit-v1, RTEB's \#19, rises to task rank 3. The two jina-v5 variants, tied with each other on both leaderboards, differ by 12 task ranks.}
  \label{fig:transfer}
\end{figure}

To address this evaluation gap, we introduce \benchname{} (\textbf{REL}ation \textbf{EV}idence \textbf{R}etrieval), a benchmark explicitly designed to isolate fine-grained relational evidence retrieval at scale. We evaluate \statNModels competitive retrieval systems and \statNRerankers rerankers on \benchname, combining top-performing open-weight models from the MTEB and RTEB leaderboards with two late-interaction retrievers. Our findings reveal a severe performance ceiling across all paradigms: every evaluated system falls far short of solving the task, with the top-performing model, ColBERTv2 (110M parameters), achieving a Precision@$R$ of only $\statBestRPrec$. Crucially, performance on \benchname does not correlate with standings on standard retrieval benchmarks such as RTEB (Figure~\ref{fig:transfer}), indicating that relation evidence retrieval requires a fundamentally different retrieval skill not captured by existing leaderboards. Instead, the two late-interaction systems significantly outperform all \statNDense dense models regardless of parameter count, and in a controlled comparison of jina-embeddings-v4's dense and late-interaction modes, which share the same backbone and training run, late interaction raises nDCG@10 from 0.229 to 0.346.

Our main contributions are: (i)~we formalize the task of Relation Evidence Retrieval and introduce \benchname, a large-scale benchmark across over 1{,}000 queries and 1M passages; (ii)~we establish a rigorously calibrated LLM annotation pipeline validated against human gold judgments to produce over 2M human-validated relevance labels; and (iii)~we conduct a comprehensive evaluation across dense, late-interaction, and reranking paradigms, showing that general leaderboard rankings like RTEB fail to predict exact-relation retrieval performance while identifying fundamental architectural failure modes.

%% file: sections/02_related_work.tex
\section{Related Work}
\label{sec:related}

\paragraph{Retrieval benchmarks.}
BEIR~\citep{thakur2021beir} and MTEB~\citep{muennighoff2023mteb} established
heterogeneous zero-shot evaluation for retrievers and embeddings;
RTEB~\citep{liu2025rteb} adds held-out retrieval-focused evaluation, and
BRIGHT~\citep{su2024bright} targets reasoning-intensive queries.
\benchname instead evaluates a single sharply defined capability,
exact-relation evidence, focusing on a regime akin
to the TREC Total Recall track~\citep{roegiest2015totalrecall}.
Our findings complement recent work on maintaining embedding leaderboards~\citep{enevoldsen2025maintaining} by demonstrating that high leaderboard rankings do not translate to strong performance
on evidence retrieval (\S\ref{sec:analysis}).
KILT~\citep{petroni2021kilt} grounds knowledge-intensive tasks in Wikipedia, and
its slot-filling tasks \citep{levy2017zero,elsahar2018trex} even pose
(subject, relation) queries, but provenance there supports a single
downstream answer rather than an exhaustive evidence set.
While instruction-following retrieval benchmarks~\citep{weller2024followir} and
instruction-trained retrievers~\citep{su2023instructor,weller2025promptriever}
evaluate explicit natural-language instructions, \benchname primarily targets
structured relational constraints implicit in concise queries
(Appendix~\ref{app:comparison} includes a feature comparison table across benchmarks). We nevertheless test this paradigm
in reranking (\S\ref{sec:rerank}) with explicit $(t, r, e)$ instructions.

\paragraph{Entity and relational retrieval.}
Recent work on structured retrieval conditions on entity \emph{types} rather than open semantic relations:
NERetrieve~\citep{katz2023neretrieve} and NER Retriever~\citep{shachar2025nerretriever}
define type-conditioned exhaustive retrieval, while QUEST~\citep{malaviya2023quest}
and QAMPARI~\citep{amouyal2023qampari} target list answers collected across paragraphs.
The TREC Entity track~\citep{balog2010entity} targeted entity homepages rather than
paragraph evidence, while in STaRK~\citep{wu2024stark} relations are restricted to an explicit graph.
Conversely, relation extraction (RE) \citep{zhang2017tacred,yao2019docred} and TAC KBP slot filling \citep{ji2011kbp}
map text to structured relations under fixed schemas, but running heavy neural extraction models across a large corpus is computationally prohibitive at query time for online ad-hoc queries. Unlike KBP slot filling, where a query names a single entity and a fixed slot and systems return filler values with supporting justification \citep{ji2011kbp}, \benchname leaves one argument open as an entity type, uses open-vocabulary relations, and scores the retrieval of every asserting paragraph rather than extracted values. Distant supervision \citep{mintz2009distant} scales offline extraction but accepts crude entity co-occurrence.
\benchname bridges these paradigms by extending type-conditioned entity retrieval by one relational hop: evaluating ad-hoc retrieval of paragraphs that explicitly assert an open-vocabulary relation $r$ between a dynamic entity type $t$ and an anchor entity $e$, penalizing co-occurrence without assertion \citep{riedel2010modeling}.

%% file: sections/03_task.tex
\section{Task Definition}
\label{sec:task}

\paragraph{Relational queries.}
Broadly defined, a relational evidence query is a triple $q = (t \mid e,\, r,\, t \mid e)$,
where $r$ is a \textbf{relation} (e.g., \emph{partnered with}) and each entity argument can be either a \textbf{dynamic entity type} $t$ (e.g., \emph{Technology Companies}) or an \textbf{anchor entity} $e$ (e.g., \emph{NVIDIA}). Systems receive each query solely as a single natural-language sentence (``\emph{Technology companies partnered with NVIDIA.}''); Crucially, the relations and dynamic entity types do not come from closed lists, but are open-ended natural language descriptions \citep[cf.][]{ling2012fine,choi2018ultrafine}.

The three query components stress different retrieval capabilities. To capture all three capabilities, we focus on queries of composition $(t, r, e)$ or $(e, r, t)$; for simplicity, we refer to both as $(t, r, e)$ throughout the paper.
The dynamic entity type $t$ denotes an open ended set of real-world instances $\mathcal{I}(t)$. For example, when $t$ is \emph{Technology Companies}, its instantiation set includes concrete entities such as $\mathcal{I}(t) = \{\text{\emph{Microsoft}}, \text{\emph{Micron}}, \text{\emph{TSMC}}, \dots\}$. Because relevant paragraphs almost never contain the generic type name itself, systems must identify and match these specific instantiations $x \in \mathcal{I}(t)$ rather than relying on surface-form lexical matching.
In contrast, the anchor entity $e$ is a specific, grounded entity (e.g., \emph{NVIDIA}). While $t$ requires general abstraction over a class of entities, $e$ tests precise entity resolution and coreference handling. Matching $e$ can also go beyond exact lexical matching to encompass surface-form variations, abbreviations, and entity aliases (e.g., \emph{New York}, \emph{New-York}, \emph{NY}, or \emph{NYC}) as well as coreferential mentions, while strictly filtering out adjacent, subsidiary, or topically related entities.
Finally, the relation $r$ specifies the target semantic link between a $t$ instance and $e$ (e.g., \emph{partnered with}). This stresses fine-grained relational semantics and directionality. Beyond mere co-occurrence of the entities, the retriever must verify that the text explicitly asserts the exact predicate $r$ in the intended direction—distinguishing the target relation from topically adjacent, inverse, or weaker connections (e.g., differentiating a formal partnership from competitive rivalry).

\paragraph{Relevance Criteria.}
At a high level, relevance in \benchname is framed as a task-specific form of Natural Language Inference \citep[NLI;][]{dagan2006pascal}. Formally, a text passage $p$ (e.g., a paragraph) is defined as \textbf{relevant} (an evidence passage) for a query $q = (t, r, e)$ if $p$ clearly entails that the target relation $r$ holds between a concrete entity instance $x \in \mathcal{I}(t)$ and the anchor entity $e$. Treating $p$ as an NLI premise, $p$ is relevant if and only if it supports the relational hypothesis $r(x, e)$ under self-contained textual evidence.

Operationalizing this holistic NLI framing requires $p$ to satisfy five strict criteria without relying on cross-document synthesis or unstated background knowledge:
\textbf{Type Instantiation:} $p$ must name a concrete instance $x$ that belongs to the dynamic entity type $t$.
\textbf{Anchor Grounding:} $p$ must explicitly refer to the target anchor entity $e$.
\textbf{Relational Entailment:} $p$ must explicitly assert or unambiguously entail the exact predicate $r$ between $x$ and $e$.
\textbf{Directionality:} for directional relations, the predicate must hold in the queried direction ($r(x, e)$, rather than $r(e, x)$).
\textbf{Epistemic Factuality:} $p$ must state $r(x, e)$ as an established fact. Hypothetical, planned, negated, or terminated relations do not satisfy entailment. Factuality is assessed per paragraph, without a reference time: a completed past relation (\emph{partnered in 2019}) is positive, while a relation the paragraph reports as ended is negative. Labels thus capture what each paragraph asserts, which keeps single-passage evidence retrieval well defined; tracking how a relation changes over time across documents is a natural downstream step (Appendix~\ref{app:examples}). Appendix~\ref{app:prompts} summarizes the criteria with positive and negative examples.

\paragraph{Metrics.}
Following standard pooled evaluation \citep{zobel1998reliable}, metrics are computed against the judged pool (\S\ref{ssec:systems}).
Let $R_q$ be the number
of known positive paragraphs for query $q$ under the benchmark's label
set;
\textbf{nDCG@10} (binary gain), the primary metric in RTEB \citep{liu2025rteb} and BEIR \citep{thakur2021beir}, captures early ranking quality at a fixed depth, independently of evidence-set size;
\textbf{Precision@$R$} (R-precision; \citealp{buckley2000evaluating})
--- the fraction of the top-$R_q$ retrieved paragraphs that are
positive, evaluated at the rank where precision and recall coincide --- captures
how well a system ranks the \emph{entire} known evidence set;
\textbf{Recall@$k$} ($k \le \statPoolDepth$) tracks coverage at depth;
and \textbf{Precision@$k$}, \textbf{MRR}, and \textbf{Success@$k$}
complete the picture. All metrics are
macro-averaged over all queries with at least one known positive.

%% file: sections/04_benchmark.tex
\section{The \benchname Benchmark}
\label{sec:benchmark}

To evaluate fine-grained evidence retrieval under open-domain conditions, we introduce \benchname. The benchmark pairs open-ended relational queries across diverse domains with a shared Wikipedia paragraph corpus, requiring systems to verify explicit relational assertion rather than topical co-occurrence. We construct \benchname via a four-stage pipeline: (1)~query synthesis (\S\ref{ssec:queries}), (2)~corpus mining (\S\ref{ssec:corpus}), (3)~candidate pooling (\S\ref{ssec:systems}), and (4)~relevance judging (\S\ref{ssec:labeling}).

\subsection{Query Set Construction}
\label{ssec:queries}

Evaluating relational evidence retrieval requires a query set that reflects realistic information-seeking needs while spanning diverse domains, abstraction levels, and target relations. Following established LLM-assisted query generation techniques~\citep{bonifacio2022inpars,dai2023promptagator}, we synthesize evaluation queries using GPT-5.4~\citep{openai2026gpt54}.

Each generation call accepts a prompt containing system instructions, few-shot demonstrations, a target domain, and output formatting guidelines. A primary constraint in the prompt governs the scope of relations $r$: to ensure evidence is naturally distributed across multiple corpus documents rather than concentrated in a single source, relations must be \emph{semantically reusable}—that is, predicates that multiple distinct real-world instances $x \in \mathcal{I}(t)$ can plausibly satisfy with $e$ (e.g., \emph{partnered with}). We explicitly instruct the model to avoid deterministic, one-to-one relations where the triplet yields a unique entity $x$ (e.g., \emph{authored by}, \emph{born in}).

Each successfully generated query record consists of:
The natural-language query text (e.g., ``\emph{Technology companies partnered with NVIDIA.}'');
The underlying triple decomposition $q = (t, r, e)$;
A few example instantiated sentences (e.g., ``\emph{Microsoft partnered with NVIDIA.}'').
These candidate instances are used solely to seed candidate paragraph retrieval during corpus construction (\S\ref{ssec:corpus}) and are not provided to evaluated systems.

\looseness=-1
To scale generation across diverse topics, queries are dynamically steered across 30 distinct domains specified in the generation prompt. Post-generation, candidate queries undergo two-stage deduplication (exact string matching and semantic embedding similarity) to ensure novelty, followed by a preliminary labeling pass with MiniMax-M2.5~\citep{minimax2026minimaxm2seriesminiactivations} to discard queries yielding zero corpus evidence.
\looseness=-1

The final query-set contains \statNQueries instances covering \statNRelations unique relations, \statNTypes unique dynamic entity types, and \statNConstants unique anchor entities. Representative query examples are provided in Appendix~\ref{app:examples}.

To assess naturalness, we adapt the rating protocol of MoNaCo~\citep{wolfson2026monaco}, a benchmark of human-written questions. Four raters judged 200 queries for whether each represents a realistic information need and who most likely wrote it (a domain expert, an everyday user, or a machine). Raters judged 60\% of the rated queries a probable or definite realistic need, and attributed only 22\% to a machine. This is on par with MoNaCo's human-written questions (20\%) and below QUEST (41\%) and QAMPARI (43\%), which MoNaCo classifies as partially machine-generated (Appendix~\ref{app:queryval}).

\subsection{Corpus Construction}
\label{ssec:corpus}

To build a realistic, large-scale factual corpus, we construct a unified paragraph collection $\mathcal{P}$ from a paragraph-segmented snapshot of English Wikipedia (snapshot, checkpoints, and license details are provided in Appendix~\ref{app:repro}). Candidate paragraphs are mined using two complementary first-stage retrievers: BM25 and the learned sparse retriever SPLADE~\citep{formal2021splade}.

For each query $q$, candidate paragraphs are retrieved using two distinct query formulations:
The top 1{,}000 paragraphs retrieved by both BM25 and SPLADE using the natural-language query text as well as
the top 100 paragraphs per instantiated example sentence generated during query construction (\S\ref{ssec:queries}).
This dual strategy is crucial for handling dynamic entity types ($t$). Because relevant passages almost exclusively mention concrete instances ($x \in \mathcal{I}(t)$, e.g., \emph{Microsoft}, \emph{Micron}) rather than generic type names (\emph{Technology Companies}), seeding the candidate set with instantiated sentences guarantees that the corpus contains high-yield evidence paragraphs that standard surface-form query matching would miss.

Taking the union of retrieved candidates across all \statNQueries queries yields a single shared corpus $\mathcal{P}$ consisting of \statNCorpus unique paragraphs (with a median per-query candidate pool of \statCandidatesMedian). Crucially, all evaluated systems index and search this full global corpus $\mathcal{P}$, rather than a pre-filtered per-query candidate set. Finally, because BM25 and SPLADE seed the corpus, they are excluded from the judged pool and the main comparison; we report their scores for reference in Appendix~\ref{app:sparse}.

\subsection{Evaluated Systems and Pooling}
\label{ssec:systems}

We evaluate the top-10 open-weight models from both the MTEB English
leaderboard~\citep{muennighoff2023mteb} and the retrieval-focused RTEB
English leaderboard~\citep{liu2025rteb}, as captured in a
\statSnapshotDate snapshot. The two lists overlap in four
models, yielding \statNDense distinct single-vector dense embedding models
(0.6B--14B parameters; see Appendix~\ref{app:models} for complete model specifications, embedding strategies, query instructions, and licenses).
To probe the impact of scoring architecture, we supplement these with two \emph{late-interaction} (multi-vector) retrievers: ColBERTv2~\citep{santhanam2022colbertv2} (110M parameters) and the late-interaction mode of jina-embeddings-v4~\citep{gunther2025jinav4}. These models score via token-level MaxSim (summing each query token's maximum similarity to any passage token) rather than a single dense vector, though both also differ from the dense panel in training data and objective.

All systems index the full corpus and perform exact searches without approximation errors. Dense models score paragraphs via cosine similarity following their prescribed embedding strategies and query instructions, while late-interaction models compute exact MaxSim~\citep{khattab2020colbert}. Systems receive only the natural-language query sentence, without access to the $(t, r, e)$ decomposition or example instances. Reproducibility details appear in Appendix~\ref{app:repro}.

Candidate pairs for evaluation are collected by \emph{pooling}~\citep{zobel1998reliable}:
the candidate pool is the per-query union of every system's top-\statPoolDepth
results, yielding \statNJudgedMain candidate (query, paragraph) pairs. All reported
metrics are relative to this pooled label set.

\subsection{Relevance Labeling}
\label{ssec:labeling}

\paragraph{Judge selection and validation.}
Each candidate pair is labeled independently by an LLM judge using a binary prompt operationalizing the five criteria of \S\ref{sec:task}. Following established practices for LLM-based relevance assessment~\citep{thomas2024llm,upadhyay2024umbrela}, we selected and validated the judge empirically against human gold annotations.

To ensure unbiased evaluation, human annotations were split into a 100-pair tuning set (used to evaluate judge candidates and refine prompt instructions) and a 100-pair held-out set (annotated after freezing the protocol). We selected GPT-5.2~\citep{openai2025gpt52} at medium reasoning effort, which reaches \statJudgeAgreementHeld{} agreement with human gold on the held-out set (Cohen's $\kappa \approx \statJudgeKappaHeldRound$; \citealp{cohen1960coefficient}). A second annotator relabeled 100 of the gold pairs: the two annotators agree on 87.0\% ($\kappa=0.73$), and the judge agrees with the second annotator on 86.0\% ($\kappa=0.71$), on par with human--human agreement. Candidate model comparisons, full agreement matrices, and cost analyses appear in Appendices~\ref{app:agreement} and~\ref{app:cost}.

\paragraph{Full-corpus labeling and query filtering.}
The frozen configuration labeled all \statNJudgedMain candidate pairs in the initial pool. For queries where the number of identified positives approached or exceeded the initial pooling depth, we iteratively extended the judged pool (\statNJudgedDelta additional pairs), bringing the total to \statNJudged judged pairs and yielding \statNPositives positives (\statPosRate of judged pairs). Crucially, every system's top-\statPoolDepth results are fully judged, so no evaluated system contains unjudged paragraphs in its top-\statPoolDepth---eliminating unassessed false-negative penalties common in standard pooled collections~\citep{thakur2024touche}. Finally, we excluded the \statNZeroR queries that yielded no pooled positives ($R_q = 0$), as ranking metrics cannot be computed without ground-truth targets, leaving \statNEval queries for final evaluation. Table~\ref{tab:stats} summarizes the resulting benchmark. Extended pooling mechanics are detailed in Appendix~\ref{app:delta}, and all prompts described in this section are provided in Appendix~\ref{app:prompts}.

\begin{table}[thbp]
\centering
\footnotesize
\begin{tabular}{lr}
\toprule
Queries (evaluated: $R_q>0$) & \statNQueries{} (\statNEval) \\
Corpus paragraphs & \statNCorpus \\
Judged (query, paragraph) pairs & \statNJudged \\
\quad positives & \statNPositives \\
$R_q$: median / mean / max & \statRMedian\ / \statRMean\ / \statRMax \\
\bottomrule
\end{tabular}
\caption{\benchname dataset statistics. $R_q$ represents positives per query}
\label{tab:stats}
\end{table}

%% file: sections/06_results.tex
\section{Results \& Analysis}
\label{sec:results}

\subsection{Results}
\label{ssec:results}

\begin{table*}[t]
\centering
\footnotesize
\setlength{\tabcolsep}{5pt}
\begin{tabular}{rllrrrrrrrr}
\toprule
\# & Model & Type & Params & MTEB & RTEB & nDCG@10 & P@10 & P@$R$ & MRR & R@500 \\
\midrule
\input{sections/tables/leaderboard_rows.tex} 
\bottomrule
\end{tabular}
\caption{Main results: overall retrieval metrics (macro-averages) across \statNModels models sorted by nDCG@10.
MTEB/RTEB = overall leaderboard rank (\textendash{} = unlisted). Best per column in bold.
}
\label{tab:main}
\end{table*}

\paragraph{Main Results.}
Table~\ref{tab:main} summarizes the overall retrieval metrics across \statNModels of the strongest publicly available models. All figures in Table~\ref{tab:main} represent macro-averages across queries. The table reveals that baseline performance is strikingly low across the board, with the top-performing system reaching an nDCG@10 of only \statBestNDCG{} and a Precision@$R$ (P@$R$) of \statBestRPrec. In practical terms, this means that when retrieving a candidate set sized to match the number of true positives ($R$), roughly three out of every four paragraphs returned by the best model are false positives.

This failure profile is consistent across models: while the best retriever finds at least one piece of valid evidence for most queries (Success@10 = 0.79; MRR = \statBestMRR), it struggles to separate the complete evidence set from near-misses, recovering only 69\% of known positives even at depth \statPoolDepth{} (a limitation that second-stage reranking mitigates only partially; see \S\ref{sec:rerank}).
Full recall sweeps across cutoffs $k$ and difficulty analyses appear in Appendix~\ref{app:recall}. Full Holm-corrected pairwise tests~\citep{holm1979simple} and effect sizes appear in Appendix~\ref{app:significance}.

\paragraph{Late interaction leads on every metric.}
\looseness=1
The two late-interaction systems occupy ranks 1--2 across every reported evaluation metric. ColBERTv2 significantly outperforms all 17 competing systems on nDCG@10;
even its narrowest margin, over jina-v4-late, is statistically significant ($p = 0.002$, two-sided Wilcoxon, Holm-corrected). On P@$R$, the two late-interaction architectures are statistically indistinguishable, yet both significantly outperform all 16 single-vector dense models.
The performance gap is substantial: ColBERTv2 leads the top-performing dense model by $+0.06$ nDCG@10 ($+19\%$ relative improvement) despite requiring two orders of magnitude fewer parameters than the largest dense baselines.
This advantage is not explained by training data alone: the single-vector mode of jina-embeddings-v4, which shares its backbone and training run with jina-v4-late, reaches only 0.229 nDCG@10 versus 0.346 ($p<10^{-41}$, paired Wilcoxon), below 12 of the \statNModels systems in Table~\ref{tab:main}. We report only nDCG@10 for this run, since it was not part of the judged pool.

%% file: sections/tables/leaderboard_rows.tex
1 & ColBERTv2 & late & 0.11B & 308 & --- & \textbf{0.375} & \textbf{0.345} & \textbf{0.245} & \textbf{0.547} & 0.687 \\
2 & jina-v4 (late) & late & 3.9B & --- & --- & 0.346 & 0.322 & 0.242 & 0.519 & \textbf{0.716} \\
\midrule
3 & ICT-Querit-v1 & dense & 4B & 34 & 19 & 0.316 & 0.294 & 0.197 & 0.479 & 0.577 \\
4 & Qwen3-Emb-8B & dense & 8B & 4 & 11 & 0.304 & 0.286 & 0.203 & 0.458 & 0.582 \\
5 & Qwen3-Emb-4B & dense & 4B & 6 & 178 & 0.298 & 0.280 & 0.192 & 0.448 & 0.534 \\
6 & jina-v5-omni-small & dense & 1.6B & 11 & 21 & 0.288 & 0.267 & 0.183 & 0.447 & 0.539 \\
7 & MoD-Embedding & dense & 4B & --- & 9 & 0.280 & 0.260 & 0.184 & 0.439 & 0.539 \\
8 & Octen-4B & dense & 4B & --- & 6 & 0.271 & 0.252 & 0.181 & 0.432 & 0.550 \\
9 & jasper-en-vl-v1 & dense & 1.6B & 13 & 101 & 0.271 & 0.248 & 0.186 & 0.442 & 0.577 \\
10 & Jasper-TC-600M & dense & 0.6B & \textbf{1} & 156 & 0.253 & 0.233 & 0.162 & 0.416 & 0.500 \\
11 & Octen-8B & dense & 8B & 147 & \textbf{1} & 0.251 & 0.234 & 0.173 & 0.412 & 0.549 \\
12 & Octen-0.6B & dense & 0.6B & --- & 17 & 0.247 & 0.225 & 0.159 & 0.410 & 0.481 \\
13 & F2LLM-v2-8B & dense & 8B & 9 & 15 & 0.227 & 0.204 & 0.141 & 0.397 & 0.444 \\
14 & F2LLM-v2-4B & dense & 4B & 14 & 18 & 0.218 & 0.196 & 0.136 & 0.383 & 0.429 \\
15 & F2LLM-v2-14B & dense & 14B & 10 & 12 & 0.217 & 0.196 & 0.143 & 0.384 & 0.454 \\
16 & QZhou-Embedding & dense & 7B & 2 & --- & 0.205 & 0.192 & 0.122 & 0.354 & 0.369 \\
17 & LGAI-Emb-Preview & dense & 7B & 5 & --- & 0.187 & 0.177 & 0.146 & 0.324 & 0.492 \\
18 & jina-v5-text-small & dense & 0.6B & 11 & 21 & 0.109 & 0.103 & 0.073 & 0.207 & 0.265 \\

%% file: sections/07_analysis.tex
\subsection{Analysis}
\label{sec:analysis}
\label{ssec:regimes}

\paragraph{Model Size Is Not the Bottleneck.}
As the main results in Table~\ref{tab:main} demonstrate, parameter count is not
a primary driver of retrieval quality. Isolating the effect of scale across three
model families trained with identical recipes reveals that performance does not
scale monotonically with parameter count. Specifically,
F2LLM-v2 degrades significantly when expanded from 8B to 14B parameters
(Holm-corrected $p=0.025$), while Octen peaks at 4B before dropping
($p<0.001$). Even in the sole monotonic family,
Qwen3-Embedding, doubling parameters yields a
statistically non-significant gain of just $+0.006$ nDCG@10. Strikingly, the
top-performing system overall relies on a 110M parameter backbone, confirming
that brute-force LLM capacity cannot overcome the structural challenges of
\benchname.

\paragraph{Top leaderboard rank does not carry over.}
To evaluate whether established benchmark standings predict performance on exact-relation evidence retrieval, we examine how model rankings on MTEB and RTEB transfer to our task.
Across the evaluated systems listed on these leaderboards (\statSnapshotDate snapshot), the Spearman rank correlation between leaderboard standing and task rank (ordered by task nDCG@10) is remarkably weak: $\rho=+0.07$ for MTEB and $+0.14$ for RTEB (95\% CIs spanning zero; similarly low correlations across other task metrics). Figure~\ref{fig:transfer} illustrates this disconnect for top-ranked open-weight models from RTEB: top performers on general benchmarks drop substantially on our task, while lower-ranked models rise sharply. This disconnect is not an artifact of aggregation: correlating task rank against each of RTEB's constituent datasets individually, no dataset shows a significant association (full per-dataset results and details in Appendix~\ref{app:perdataset}). Consequently, high general-purpose leaderboard standing does not reliably translate to success in exact-relation evidence retrieval.

\paragraph{Sparse Evidence vs. Rich Evidence Queries.}
Query difficulty on \benchname splits cleanly along evidence density.
Roughly half the dataset (\statNLowR queries) consists of \emph{sparse-evidence}
queries ($R_q < 50$), matching the regime where standard retrieval benchmarks
operate. On these queries, difficulty is fundamentally a ranking problem:
evidence is consistently retrieved within top candidate lists but scored too low,
leaving the best system with an nDCG@10 of just \statLowRBestNDCG
(P@$R = \statLowRBestRPrec$) and an \statNModels-system mean of only
\statLowRMeanNDCG.
Conversely, on \emph{rich-evidence} queries ($R_q \ge 50$), the bottleneck
shifts from ranking to coverage. Across $R_q$ buckets the two metrics move in
opposite directions: the best system's nDCG@10
rises monotonically from 0.15 ($R_q \le 4$) to 0.73 ($R_q \ge 500$) --- with
many positives, filling the top-10 is easy --- while its Recall@500 falls from
0.82 to 0.41. Notably, most of this recall loss (0.82 to 0.61 through
$R_q \le 499$) occurs where the depth-500 ceiling is not yet binding; only in
the largest bucket does list capacity itself become the constraint. Rich-evidence queries are thus easy
to rank but hard to cover --- no fixed-depth list contains the full evidence
set --- while sparse-evidence queries are the reverse: easy to cover but hard
to rank, with the evidence nearly always retrieved yet scored too low.
(Full metric breakdowns across fine-grained $R_q$ buckets:
Appendix~\ref{app:recall}.)

\subsubsection{Error Analysis}
\label{ssec:anatomy}

\begin{table}[tb]
\centering
\footnotesize
\setlength{\tabcolsep}{5pt}
\input{sections/tables/fp_cells_table.tex} 
\caption{Composition of the \statFpNPairs unique false positives across error types for ColBERTv2 (CB) and ICT-Querit-v1 (ICT, top dense retriever). \checkmark\ denotes the presence of dynamic entity type instance $t$, relation $r$ (between any arguments), or anchor entity $e$, respectively.}

\label{tab:fpcells}
\end{table}

\looseness=-1
Aggregate performance metrics quantify accuracy but mask the qualitative nature of high-ranking retrieval errors. To diagnose why models score irrelevant passages highly, we audit the top-10 false positives per evaluated query for the two strongest systems: ColBERTv2 (late-interaction) and ICT-Querit-v1 (the top-performing dense model). This yields \statFpNPairs unique false-positive (query, paragraph) pairs.

For each pair, we prompt the benchmark judge model (GPT-5.2, medium reasoning effort; \S\ref{ssec:labeling}) to evaluate three independent \emph{presence} conditions from the paragraph alone: (i)~whether it contains a named instance of target dynamic entity type $t$, (ii)~whether it expresses relation $r$ between \emph{any} arguments, and (iii)~whether it mentions anchor entity $e$. These binary factors partition false positives into eight different error types.
Evaluated on \statFpGoldN author-labeled pairs, this automated classification matches human annotation with \statFpCellAgree{} exact
agreement ($\kappa \approx \statFpCellKappaRound$; protocol, complete breakdowns and error examples in Appendix~\ref{app:fptax}).
Table~\ref{tab:fpcells} summarizes the resulting error-type distribution.

\paragraph{Vector representations fail to enforce conjunctive presence.}
Across both architectures, the vast majority of false positives (70--80\%) lack at least one required query component. This highlights a fundamental weakness of single-vector and token-level retrievers: vector-space similarity fails to enforce a structural ``boolean AND'' over multi-part query constraints. In particular, passages that mention both entities ($t$ and $e$) but omit the target relation $r$ represent the single largest category of partial-match errors (17.8--19.3\%), outnumbering cases where either entity is missing on its own. This underscores that even fundamental component tasks---such as isolating instance mentions or detecting relation triggers---remain unresolved hurdles for modern retrievers.

\paragraph{Late interaction enforces component presence.}
System-level comparisons reveal clear architectural trade-offs. Late-interaction (ColBERTv2) makes fewer missing-type errors than the top single-vector dense model (ICT-Querit-v1). By maintaining unpooled token representations and scoring via MaxSim, late-interaction models implicitly better enforce token-level presence, acting as a soft conjunctive filter that guarantees query concepts physically appear in the candidate passage. This structural advantage in verifying component presence is consistent with late-interaction models outpacing single-vector dense baselines on relational benchmarks.

\paragraph{Presence is insufficient: Semantic binding is the ultimate bottleneck.}
Crucially, ensuring component co-occurrence does not guarantee evidence validity. In nearly a third of ColBERTv2's top false positives ($\approx 30\%$), all three query components are present in the passage (first row), yet the candidate is non-evidence because relation $r$ does not actually bind target instance $x \in \mathcal{I}(t)$ to anchor entity $e$ (e.g., $r$ holds between $x$ and an unrelated entity). Relational evidence retrieval thus requires far more than multi-concept co-occurrence; it demands fine-grained semantic argument binding, establishing a demanding benchmark frontier that current indexing and scoring paradigms fail to resolve.
To illustrate, consider the query from Figure~\ref{fig:concept}.
ColBERTv2 ranks sixth a false-positive paragraph stating that ``Wiwynn partnered with IBM to enhance its infrastructure\ldots'' and later that Wiwynn ``showcased its AI computing solutions based on the NVIDIA GB200 NVL72 system'': the paragraph contains a qualifying company, a partnership, and NVIDIA, but the partnership holds between Wiwynn and IBM, not NVIDIA.

%% file: sections/tables/fp_cells_table.tex
\begin{tabular}{lcccrr}
\toprule
& $t$ & $r$ & $e$ & CB & ICT \\
\midrule
All 3 components & \checkmark & \checkmark & \checkmark & 29.8\% & 20.9\% \\
\midrule
\multirow{3}{*}{2/3 components} & \checkmark & --- & \checkmark & 19.3\% & 17.8\% \\
 & \checkmark & \checkmark & --- & 12.6\% & 15.7\% \\
 & --- & \checkmark & \checkmark & 15.2\% & 14.1\% \\
\midrule
\multirow{3}{*}{1/3 components} & \checkmark & --- & --- & 4.8\% & 9.1\% \\
 & --- & --- & \checkmark & 13.6\% & 15.7\% \\
 & --- & \checkmark & --- & 2.5\% & 3.4\% \\
\midrule
No components & --- & --- & --- & 2.2\% & 3.3\% \\
\bottomrule
\end{tabular}

%% file: sections/07b_reranking.tex
\section{Reranking}
\label{sec:rerank}

\begin{table}[t]
\centering
\footnotesize
\setlength{\tabcolsep}{2.4pt}
\begin{tabular}{lrr}
\toprule
Reranker & P@$R$ ($\Delta$) & nDCG@10 ($\Delta$) \\
\midrule
\input{sections/tables/rerank_rows.tex} 
\bottomrule
\end{tabular}
\caption{Reranking each retriever's top-\statPoolDepth candidates
(pointwise rerankers), macro-averaged over the \statNModels
retrievers of Table~\ref{tab:main}. Parenthesized $\Delta$ = mean gain
over the first stage; ``$+$\,instr.''\ = with the per-query
task instruction; protocol in Appendix~\ref{app:rerank}. Best per column
in bold.}
\label{tab:rerank}
\end{table}

A cross-encoder reranker is a natural next step following and addressing our first-stage results and limitations (\S\ref{sec:results}): first-stage
retrievers encode query and passage independently, and a model that reads
them jointly~\citep{nogueira2019passage} could supply the relation
sensitivity that the first stage lacks. We evaluate \statNRerankers of the strongest open-weight rerankers across major model families on every retriever's top-\statPoolDepth candidates using the same query set as Table~\ref{tab:main}. For instruction-following rerankers, we test both standard search prompts and a specialized \emph{task instruction} that explicitly specifies the entity type $t$, the exact relation $r$, and the anchor entity $e$.

\paragraph{Every retriever improves but most headroom remains.}
Table~\ref{tab:rerank} summarizes the reranking performance across all evaluated first-stage retrievers. Pointwise reranking consistently improves retrieval: the top configuration (Qwen3-8B with task instructions) achieves an average P@$R$ gain of \statRerankBestDelta{} across retrievers (with per-retriever gains ranging from \statRerankBestGainLo{} to \statRerankBestGainHi{}), and all 18 retrievers improve significantly. Capacity
is again not the differentiator: the 33M MS-MARCO cross-encoder performs
on par with the 2.5B bge-v2-gemma. Nor does comparing candidates against
each other help: the two listwise rerankers, which read the candidate
list jointly instead of scoring one (query, paragraph) pair at a time,
also fall in the middle of the panel. Yet
even the best configuration reaches only
P@$R=\statRerankBestPR$ averaged across first stages (best single
pipeline \statRerankBestCellPR): on average, fewer than a third of the
paragraphs in its top-$R$ list are true evidence. The ceiling is
not first-stage recall: a
perfect rerank of a top-500 list attains P@$R$ equal to Recall@500
(for $R_q\le500$), bounded at 0.687--0.716 for the top two retrievers,
so the best pipeline recovers about a quarter
of the headroom between the best first-stage P@$R$ (\statBestRPrec) and
this ceiling. At the same time, reranking nearly doubles nDCG@10
(\statRerankFirstStageNDCG{} $\to$ \statRerankBestNDCG): the head of the
ranking improves substantially while the full evidence set remains out
of reach. Full reranker panel details, listwise evaluations, and recall ceiling analyses appear in Appendices~\ref{app:recall} and~\ref{app:rerank}.

\paragraph{Task instructions yield larger gains than added capacity.}
On Qwen3-8B, swapping the default web-search instruction for the task
instruction raises mean P@$R$ from 0.256 to \statRerankBestPR{}
(significant for all 18 retrievers), a larger gain than doubling the
reranker's parameters yields (4B $\to$ 8B: 0.245 $\to$ 0.256). Specifying
the target relation thus helps more than additional capacity, although
performance remains far below the recall ceiling. The instruction does
not help uniformly, however: the same text hurts bge-v2-gemma (0.232
$\to$ 0.215, significantly worse on all 18).

%% file: sections/tables/rerank_rows.tex
none (first stage) & 0.170 & 0.259 \\
\midrule
Qwen3-8B\,$+$\,instr. & \textbf{0.292\,{\scriptsize(+0.122)}} & \textbf{0.514\,{\scriptsize(+0.255)}} \\
Qwen3-8B & 0.256\,{\scriptsize(+0.085)} & 0.404\,{\scriptsize(+0.144)} \\
Qwen3-4B & 0.245\,{\scriptsize(+0.075)} & 0.408\,{\scriptsize(+0.149)} \\
ms-marco-MiniLM & 0.232\,{\scriptsize(+0.062)} & 0.410\,{\scriptsize(+0.151)} \\
bge-v2-gemma & 0.232\,{\scriptsize(+0.062)} & 0.384\,{\scriptsize(+0.125)} \\
GTE-ModernColBERT & 0.228\,{\scriptsize(+0.058)} & 0.357\,{\scriptsize(+0.097)} \\
bge-v2-m3 & 0.223\,{\scriptsize(+0.053)} & 0.390\,{\scriptsize(+0.131)} \\
ColBERTv2 & 0.222\,{\scriptsize(+0.052)} & 0.371\,{\scriptsize(+0.112)} \\
bge-v2-gemma\,$+$\,instr. & 0.215\,{\scriptsize(+0.045)} & 0.370\,{\scriptsize(+0.111)} \\
mxbai-large-v2 & 0.201\,{\scriptsize(+0.030)} & 0.266\,{\scriptsize(+0.007)} \\

%% file: sections/08_conclusion.tex
\section{Conclusion}
\label{sec:conclusion}

\benchname operationalizes relation evidence retrieval with \statNJudged
pool-relative labels from a human-validated LLM judge. Current retrievers
and rerankers fall dramatically short—the top retriever reaches only
P@$R=\statBestRPrec$ ($\text{nDCG}@10=\statBestNDCG$), and even task-instructed
rerankers reach an average P@$R$ of only \statRerankBestPR{}, failing to resolve
top-ranked distractors that match dynamic entity types and constants without asserting
the queried relation. By exposing this fundamental blind spot, \benchname provides
a rigorous target for training relation-aware retrievers and instruction-tuned
encoders~\citep{weller2025promptriever}. Given that general retrieval leaderboards
fail to predict relation accuracy, we call for incorporating \benchname into
broader evaluation suites such as RTEB~\citep{liu2025rteb} to drive the next
generation of relation-aware retrieval engines.

%% file: sections/09_limitations.tex
\paragraph{LLM-generated queries.}
Queries are LLM-generated rather than sampled from real user logs. Domain
steering and semantic deduplication promote diversity, but the query
distribution reflects what the generating model considers a plausible
relational information need, and may underrepresent queries real analysts
issue. A human rating study (Appendix~\ref{app:queryval}) places their
perceived naturalness alongside MoNaCo's, but with one rater per query it
cannot separate rater from query effects. The generation prompt's reusability requirement also bars one-to-one
relations (\emph{authored by}, \emph{born in}; \S\ref{ssec:queries}), so
whole relation families common in KBP slot inventories are out of scope.
The strict triple structure is a further simplification: real relational
needs can involve multiple relations or qualifiers (time, location).

\paragraph{Strict factuality.}
Criterion 5 of \S\ref{sec:task} counts only relations asserted as current
or completed fact; planned, negated, or terminated relations are negatives.
Some motivating applications require precisely the excluded signal: a
terminated partnership is itself a relevant fact for an analyst, and
refuting
evidence is central to fact verification. The framework can express such
needs as separate relations (e.g., \emph{ended partnership with} as its
own relation
$r$), and the strict binary setting is a deliberate simplification that
keeps the evaluation controlled, but \benchname as released does not test
status-qualified
retrieval.

\paragraph{LLM relevance labels.}
Ground truth is produced by a single LLM judge, not trained human
annotators. We mitigate this by selecting the judge empirically among eleven
configurations and measuring its error against human annotation
(\statJudgeAgreementHeld agreement on the held-out half, Cohen's
$\kappa=\statJudgeKappaHeld$; \statJudgeAgreement{} and \statJudgeKappa{}
pooled over all \statNHumanGold pairs; \S\ref{ssec:labeling}).
The residual disagreement concentrates on borderline relational assertions
(implication strength, partial direction), where human annotators also
differ most (Appendix~\ref{app:agreement}).

\paragraph{Pool-relative evaluation.}
Labels cover the union of all evaluated systems' top-\statPoolDepth results
(plus the extended pools of Appendix~\ref{app:delta}); recall is therefore \emph{relative} to this
pool, and a future system retrieving positives outside it would be
undervalued, as in any pooled test collection.
$R_q$, and with it P@$R$,
is pool-relative in the same sense: ``exact'' P@$R$ means every top-$R_q$
paragraph is judged, not that all corpus positives are known.

\paragraph{Second-stage reranking.}
The reranking study (\S\ref{sec:rerank}) permutes each retriever's
existing top-\statPoolDepth, so it measures ranking, not recall: a reranker
cannot surface evidence the first stage never retrieved, and its ceiling is
bounded by first-stage recall (quantified in \S\ref{sec:rerank}).

\paragraph{Contamination.}
All evaluated models have almost certainly seen Wikipedia text during
pretraining; this exposure is uniform across systems and supplies no
relation-evidence labels, so it does not by itself confer an advantage on
the task. The queries are newly generated and unpublished, so neither the
retrievers nor the judge can have seen any (query, paragraph) pair before
evaluation; the labels were produced after the corpus snapshot and are
frozen and included in the release (Appendix~\ref{app:repro}).

\paragraph{Scope.}
\benchname is English-only, Wikipedia-only, and paragraph-granularity only.
Evidence whose arguments fall on different sides of a chunk boundary is
labeled negative under the self-contained criterion of \S\ref{sec:task};
this lowers $R_q$ but affects every system equally.
Relational evidence in other languages, genres (news, scientific text), or at
other granularities may behave differently. The evaluated model set reflects
the open-weight tops of the MTEB/RTEB leaderboards as of \statSnapshotDate;
leaderboards move
quickly, though the failure mode we measure is unlikely to be specific to
particular checkpoints. Each system was run once (retrieval is
deterministic given the index); variance estimates come from the per-query
distribution, not repeated runs. The false-positive composition analysis
(\S\ref{ssec:anatomy}) covers the two strongest systems, one per
architecture family; the error composition of the remaining dense systems
is unmeasured and may differ.

%% file: sections/10_ethics.tex
\benchname is built from English Wikipedia via a publicly released
paragraph-segmented snapshot~\citep{emergentmethods2025wikipedia}; the
underlying article text is available under CC BY-SA~4.0, and we release the
corpus paragraphs with attribution under the same license. The queries and
relevance labels are LLM outputs (GPT-5.4 and GPT-5.2 respectively,
\S\ref{sec:benchmark}) and are released as such, with the generating
models, prompts, and configurations fully documented
(Appendices~\ref{app:prompts}, \ref{app:cost}) so downstream users can
assess provenance and account for label noise; the judge's measured
disagreement with human annotation is reported in \S\ref{ssec:labeling}.
As encyclopedic text, the paragraphs may retain factual errors or biased
framing present in the source.
The benchmark contains only encyclopedic content about public entities:
queries concern organizations, places, programs, products, and works, with
a minority whose dynamic entity type is a person \emph{category} (professions such
as \emph{film directors} or \emph{athletes}); these match people described
in Wikipedia in those public, professional capacities, and no query
targets a private individual. The capability the benchmark measures --- exhaustive retrieval
of evidence for a specific relation about a target entity --- is inherently
dual-use: the same progress that serves analysts, fact-checkers, and
knowledge-base curators could serve monitoring of a named target. We bound
this risk by scope rather than denying it: the corpus is limited to public
encyclopedic text, and the release adds labels over that text, not any new
retrieval capability. Human annotation was performed by two of the authors; no crowd
or external annotators were recruited, and no personal data was collected.
LLM assistants were used to help develop the experimental code and to edit
the manuscript; the authors verified all analyses, numbers, and claims,
and take full responsibility for the paper's content.

%% file: sections/99_appendix.tex
\section{Example Queries}
\label{app:examples}

Three queries from \benchname, with their $(t, r, e)$ decomposition (systems
see only the sentence):

\begin{itemize}[itemsep=2pt,topsep=3pt]
  \item \emph{``Astronomical surveys mapping the Milky Way.''} ---
    $t$=Astronomical Surveys, $r$=\texttt{maps}, $e$=the Milky Way.
  \item \emph{``Theme parks located in Orlando.''} --- $t$=Theme Parks,
    $r$=\texttt{located\_in}, $e$=Orlando.
  \item \emph{``Modeling agencies providing talent for Paris Fashion
    Week.''} --- $t$=Modeling Agencies,
    $r$=\texttt{provides\_talent\_for}, $e$=Paris Fashion Week.
\end{itemize}

Each query additionally carries 1--6 example instances of $t$ with
instantiated sentences (e.g., \emph{``Gaia maps the Milky Way.''},
\emph{``Magic Kingdom is located in Orlando.''}), used only for corpus
construction (\S\ref{ssec:corpus}).

\paragraph{A complete example.} The running query \emph{``Technology
companies partnered with NVIDIA.''} ($t$=Technology Companies,
$r$=\texttt{partnered\_with}, $e$=NVIDIA) has 87 known positives, among them
a paragraph stating that ``Nvidia also partnered with IBM to create a
software kit that boosts the AI capabilities of Watson.'' Its hard negatives
include a paragraph in which Wiwynn ``partnered with IBM'' and separately
showcases NVIDIA-based systems (\S\ref{ssec:anatomy}), NVIDIA's own lead
paragraph describing it as ``an American technology company'', and a
navigation box of NVIDIA products (Appendix~\ref{app:fptax}).

\paragraph{Temporal cases.} For \emph{``Consumer brands partnered with the
NBA.''}, a Reebok paragraph stating that Reebok ``became the exclusive
apparel outfitter for the 29 teams in the NBA'' for ten years from the
2004--2005 season is positive: the relation is asserted as a completed past
fact. A Converse paragraph ending ``Converse was no longer the official shoe
of the NBA'' is negative, since it reports the relation as ended. Likewise,
for \emph{``Athletes sponsored by Nike.''}, a paragraph stating that Asafa
Powell ``has been under contract with Nike since 2004'' but later ``ended
his contract with Nike in mid-2010'' is negative.

\section{Query Naturalness Study}
\label{app:queryval}

We adapt the naturalness study of MoNaCo~\citep[\S4.3]{wolfson2026monaco}.
Four raters each rated a different random sample of 50 \benchname queries
(200 in total, one rater per query), seeing only the query sentence. For
each query they answered two questions: (a)~``Does this query represent a
realistic informational need?'' on a 1--5 scale (\emph{definitely not} to
\emph{definitely yes}), and (b)~``Who most likely wrote it?'' (an expert who
knows the field, an everyday user, or a machine, i.e., an LLM or a
rule-based script). Raters could skip a query they could not judge; 11
queries were skipped, leaving 189 rated. Only \benchname queries were rated;
no items from other benchmarks were mixed in.

Raters judged 60.4\% of rated queries a probable or definite realistic need
and 18.5\% probably or definitely not (mean 3.66). Table~\ref{tab:queryval}
compares the writer attributions with the nine benchmarks rated in MoNaCo.
The comparison is indicative rather than head-to-head: raters and items
differ from MoNaCo's, and our \emph{machine} option explicitly names LLMs,
which, if anything, should push answers toward \emph{machine}. With one
rater per query, rater effects cannot be separated from query effects:
per-rater means for (a) range from 2.96 to 4.46, and machine shares from
8\% to 42\%.

\begin{table}[h]
\centering
\footnotesize
\begin{tabular}{lrrrr}
\toprule
Benchmark & Expert & User & Machine & Knows ans. \\
\midrule
NQ & 13 & 80 & 7 & 1.95 \\
Mintaka & 18 & 68 & 14 & 2.68 \\
MoNaCo & 49 & 31 & 20 & 2.40 \\
\textbf{\benchname} & \textbf{49} & \textbf{29} & \textbf{22} & \textbf{2.34} \\
FanOutQA & 35 & 37 & 28 & 2.35 \\
DROP & 23 & 37 & 40 & 2.18 \\
QUEST & 24 & 35 & 41 & 2.88 \\
QAMPARI & 22 & 35 & 43 & 2.98 \\
HotpotQA & 32 & 15 & 53 & 3.57 \\
MuSiQue & 21 & 12 & 67 & 3.61 \\
\bottomrule
\end{tabular}
\caption{Who most likely wrote the query (\% of rated items), sorted by
machine share; values for the other benchmarks are from MoNaCo
\citep{wolfson2026monaco}. ``Knows ans.''\ is MoNaCo's 1--5 rating of how
likely the asker already knows the answer (lower = more natural); for
\benchname it is 6 minus the mean of question (a), a different question,
so this column is indicative only.}
\label{tab:queryval}
\end{table}

\section{Benchmark Comparison}
\label{app:comparison}

\begin{table*}[t]
\centering
\footnotesize
\setlength{\tabcolsep}{3.5pt}
\resizebox{\textwidth}{!}{%
\begin{tabular}{lp{6.5em}p{8em}p{13em}p{10em}lp{7em}}
\toprule
Benchmark & Scale & Corpus & Relevance criterion & Labels & Exhaustive & Best reported \\
\midrule
BEIR~\citep{thakur2021beir} & 18 datasets & heterogeneous & topical, per source dataset & reused human judgments & --- & 0.48 nDCG@10 (BM25+CE avg.) \\
MTEB~\citep{muennighoff2023mteb} & 58 datasets, 8 tasks & heterogeneous & task-dependent (similarity, topical retrieval) & reused human judgments & --- & 0.69 nDCG@10, Eng.\ v2 retrieval~\citep{zhang2025qwen3embedding} \\
KILT~\citep{petroni2021kilt} & 11 datasets, 5 tasks & Wikipedia (one snapshot) & provenance for downstream tasks & reused human judgments & --- & 15--82 R-Prec.$^{\dagger}$ \\
QUEST~\citep{malaviya2023quest} & 3{,}357 queries & Wikipedia & entity-set membership with implicit set operations & crowdworkers & entity sets & 0.48 Recall@100 \\
NERetrieve~\citep{katz2023neretrieve} & 500 entity types & 4M paragraphs & entity-type membership & silver (distant) & \checkmark & 0.40 R-Prec. \\
BRIGHT~\citep{su2024bright} & 1{,}384 queries & 12 datasets & reasoning-intensive relevance & curated human data & --- & 0.24 nDCG@10$^{\ddagger}$ \\
STaRK~\citep{wu2024stark} & 3 KBs, 9--14k queries each & semi-structured KBs (product, academic, biomedical) & relational constraints + textual properties over KB entities & synthesized, human-validated & entity sets & --- \\
\midrule
\benchname & \statNQueries queries & \statNCorpusApprox{} Wikipedia paragraphs (one snapshot) & exact relation between an instance of a dynamic entity type and an anchor entity & LLM judge validated against human gold ($\kappa=\statJudgeKappaHeld$, held-out) & \checkmark & \statBestNDCG nDCG@10 / \statBestRPrec P@$R$ \\
\bottomrule
\end{tabular}}
\caption{\benchname and the closest retrieval benchmarks. ``Exhaustive''
= the task asks for the complete positive set rather than early
precision. ``Best reported'' gives the strongest score reported in the
cited paper with its metric, to situate difficulty only: the benchmarks
differ in corpus, metric, and number of positives per query, so the column
is not a like-for-like comparison. BEIR: mean over its 18 zero-shot
datasets of \citet[Table 2]{thakur2021beir}.
$\dagger$~Range of the best page-level R-Precision per dataset; KILT's
R-Precision is equivalent to
Precision@1 for 9 of its 11 datasets \citep[Table 4]{petroni2021kilt}.
$\ddagger$~As originally published; reasoning-augmented pipelines on the
public leaderboard have since reported far higher scores.}
\label{tab:comparison}
\end{table*}

Table~\ref{tab:comparison} situates \benchname among the retrieval
benchmarks closest to it in corpus, task shape, or labeling method
(\S\ref{sec:related}).

\section{Evaluated Models}
\label{app:models}

\begin{table*}[t]
\centering
\scriptsize
\setlength{\tabcolsep}{3.5pt}
\begin{tabular}{llllrrl}
\toprule
Model & HuggingFace id & Type & Params & MTEB & RTEB & License \\
\midrule
\input{sections/tables/models_rows.tex} 
\bottomrule
\end{tabular}
\caption{The \statNModels evaluated systems (sorted by task nDCG@10).
MTEB/RTEB = English-leaderboard rank in the \statSnapshotDate snapshot;
--- = not on that leaderboard (the boards rank jina-v4's single-vector
mode, not the late-interaction mode evaluated here). Parameter counts
follow the model name where it
states a size, otherwise the snapshot's total-parameter count;
``unverified'' = license not determinable from the repository at snapshot
time; ``non-commercial'' = the card bars commercial use without naming a
license. Several models are released under non-commercial terms (CC BY-NC
4.0).}
\label{tab:models}
\end{table*}

Table~\ref{tab:models} lists all evaluated systems with their HuggingFace
identifiers, parameters, leaderboard ranks, and licenses. Dense models
follow their model cards' query-instruction and pooling configuration
(auto-detected from each repository's Sentence-Transformers configuration);
two required manual pinning: \texttt{LGAI-Embedding-Preview} provides no prompt
configuration and uses its E5-Mistral-style web-search instruction, and
\texttt{jasper\_en\_vision\_language\_v1} uses its non-standard
\texttt{s2p\_query} prompt key. Documents are encoded as plain text for all
models.

\section{Per-Dataset Leaderboard Correlation}
\label{app:perdataset}

\begin{table}[t]
\centering
\footnotesize
\setlength{\tabcolsep}{4.5pt}
\begin{tabular}{lrrrr}
\toprule
RTEB dataset & $n$ & $\rho$ & $p$ & $p_{\text{Holm}}$ \\
\midrule
\input{sections/tables/rteb_per_dataset_rows.tex} 
\bottomrule
\end{tabular}
\caption{Per-dataset rank correlation between each RTEB dataset's scores
(nDCG@10) and the \benchname ranking (task nDCG@10): Spearman's $\rho$
over the $n$ evaluated models scored on that dataset, sorted by $\rho$,
with raw and Holm-corrected two-sided $p$-values over the 14 testable
datasets. SWE-bench (no model overlap) is omitted.}
\label{tab:perdataset}
\end{table}

Section~\ref{sec:analysis} shows that aggregate leaderboard standing does
not transfer to \benchname. Here we test whether any \emph{constituent}
RTEB dataset does. For each of the 15 public datasets on the RTEB English
board, we restrict to the evaluated models with a published score on that
dataset, rank them by its nDCG@10, and compute Spearman's $\rho$ against
the \benchname ranking (task nDCG@10). Of the \statNModels evaluated
systems, 14 appear in the snapshot; per-dataset coverage varies
($11 \le n \le 14$) because the leaderboard leaves unevaluated cells
blank, and one dataset (SWE-bench) shares no models with our pool and is
untestable. $p$-values are Holm-corrected over the 14 testable datasets.

Table~\ref{tab:perdataset} reports the results. No dataset approaches
significance after correction (smallest $p_{\text{Holm}} = 0.41$); the
largest coefficient (CUREv1, $\rho = +0.63$, raw $p = 0.029$) is
consistent with chance under multiple comparisons. On this 14-model
intersection the correlation against the aggregate RTEB public mean is
$\rho = +0.17$, consistent with the board-subset estimate in
\S\ref{sec:analysis}. With $n \le 14$ models per test these comparisons
are underpowered to exclude moderate correlations; we therefore conclude
only that no individual RTEB dataset provides a detectable signal for
\benchname performance, echoing the aggregate result.

\section{Judge Selection and Human Validation}
\label{app:agreement}

\paragraph{Selection study.}
Eleven configurations spanning four model families relabeled a 200-pair
sample drawn stratified by the preliminary MiniMax-M2.5 labels.
Table~\ref{tab:judgestudy} scores each under the \emph{initial} prompt
against the \statNHumanGoldTune tuning-half gold labels---the human labels
that existed when the judge was selected (\S\ref{ssec:labeling}). Agreement
spans 74.0--94.0\% ($\kappa$ 0.49--0.88), so judge choice matters, and the
cheap open-weight option trails every frontier configuration by a wide
margin. We selected GPT-5.2 at medium reasoning effort: the high-effort
configurations lead the table but cost substantially more
(Appendix~\ref{app:cost}), and revising the prompt closes the gap.

\begin{table}[t]
\centering
\small
\begin{tabular}{lrr}
\toprule
Configuration & \%human & $\kappa$ \\
\midrule
GPT-5.2 high & 94.0 & 0.88 \\
Claude Opus 4.8 max & 93.0 & 0.86 \\
GPT-5.5 medium & 93.0 & 0.85 \\
GPT-5.4 high & 91.0 & 0.81 \\
GPT-5.5 high & 90.0 & 0.78 \\
GPT-5.2 medium & 88.0 & 0.74 \\
GPT-5.1 high & 86.0 & 0.70 \\
DeepSeek-v4-Pro thinking & 85.0 & 0.69 \\
GPT-5.4 medium & 84.0 & 0.65 \\
GPT-5.1 medium & 82.0 & 0.61 \\
MiniMax-M2.5 & 74.0 & 0.49 \\
\bottomrule
\end{tabular}
\caption{Judge-selection study under the initial prompt: agreement (\%) and
Cohen's $\kappa$ against the \statNHumanGoldTune tuning-half gold labels, the
human labels available when the judge was selected. ``high'' = the provider's
highest reasoning-effort setting.}
\label{tab:judgestudy}
\end{table}

\paragraph{Human gold.}
One author labeled all \statNHumanGold sampled pairs (balance 76 positive
/ 124 negative), committing each label before any model label was shown. The
\statNHumanGoldTune \emph{tuning} pairs (40 positive / 60 negative) were
annotated during the judge study and drove the
prompt iteration. The \statNHumanGoldHeld \emph{held-out} pairs (36
positive / 64 negative) were annotated only after the judge,
prompt, and labeling protocol were frozen, and entered no tuning decision.

\paragraph{Prompt iteration.}
The revision was driven by the selected configuration's error profile on the
tuning half (11 of its 12 disagreements were over-rejections): it adds
generous-matching rules for category-valued anchor entities and paraphrased
relations, a bibliographic-citation trap, and a lexical-match guard
(Appendix~\ref{app:prompts}). Tuning-half agreement with the human gold rose
from 88.0\% ($\kappa=0.74$; initial, Table~\ref{tab:judgestudy}) to 90.0\%
($\kappa=0.79$; adding the generous-matching rules) to
\statJudgeAgreementTune{} ($\kappa=0.94$; adding the lexical-match guard---the
final prompt). The $+9.0$-point initial-to-final gain is significant under
McNemar's paired test (95\% CI $+3.0$ to $+15.0$, $p=0.0117$; 10 labels
fixed, 1 regressed).

\begin{table}[t]
\centering
\small
\setlength{\tabcolsep}{4.5pt}
\begin{tabular}{lrr}
\toprule
Judge & \%human & $\kappa$ \\
\midrule
\textbf{GPT-5.2 med.\ (rev.)} & \textbf{96.0} & \textbf{0.91} \\
\quad tuning half & 97.0 & 0.94 \\
\quad held-out half & 95.0 & 0.89 \\
GPT-5.2 high (init.) & 95.0 & 0.89 \\
Claude Opus 4.8 (init.) & 93.5 & 0.86 \\
GPT-5.2 high (rev.) & 93.0 & 0.85 \\
Qwen3-235B (rev.) & 89.5 & 0.79 \\
MiniMax-M2.5 (init.) & 82.0 & 0.64 \\
\bottomrule
\end{tabular}
\caption{Judge validation on the \statNHumanGold-pair human gold: agreement
(\%) and Cohen's $\kappa$. (init.)/(rev.)\ = initial/revised prompt.
Unindented rows pool all \statNHumanGold pairs; the indented rows split the
selected judge (bold) by annotation phase (\S\ref{ssec:labeling}). Its prompt
was tuned on the tuning half, so the held-out row is the unbiased estimate;
Table~\ref{tab:judgestudy} is tuning-half only for the same reason. The
selected judge matches every heavier configuration tested here (differences
among the top configurations are within noise at $n=\statNHumanGold$).}
\label{tab:judge}
\end{table}

\paragraph{Held-out validation.}
On the \statNHumanGoldHeld held-out pairs, the frozen configuration agrees
with the human gold on \statJudgeAgreementHeld{} of pairs
($\kappa=\statJudgeKappaHeld$), against 92.0\% ($\kappa=0.82$) for the same
model under the initial prompt---a $+3.0$-point gain (5 fixed, 2 regressed;
not significant at $n=\statNHumanGoldHeld$). Pooled over all \statNHumanGold
pairs the judge reaches \statJudgeAgreement{} ($\kappa=\statJudgeKappa$) and
the prompt gain is $+6.0$ points (95\% CI $+2.0$ to $+10.0$, $p=0.0075$; 15
fixed, 3 regressed), but because the prompt was tuned on the tuning half the
held-out figure is the unbiased estimate and the one we quote.
The revision does \emph{not} help the high-effort configuration (95.0
$\to$ 93.0); it specifically rescues the medium-effort one. Cross-family
checks bound family bias: judges from other model families track the same
gold, Claude Opus 4.8 at 93.5\% and DeepSeek-v4-Pro at 89.5\%
(Table~\ref{tab:judge}).

\paragraph{Error profile and prevalence.}
The selected judge's confusion matrix against the gold is: 70 true
positives, 6 false negatives, 2 false positives, 122 true negatives
(sensitivity \statJudgeSens, specificity \statJudgeSpec). Six of the eight
residual disagreements are over-rejections, the conservative direction:
they undercount $R_q$ rather than admit spurious positives. Because pooled
pairs are only \statPosRate{} positive, label quality at scale is dominated
by the false-positive rate, which \statNHumanGoldNeg{} gold negatives bound
only loosely (95\% CI \statJudgeFPRLo--\statJudgeFPRHi). At the point
estimates, the prevalence-corrected precision of the positive labels is
$\approx\statJudgePoolPrec$; across the FPR interval it spans roughly
0.5--0.9. No value in this range threatens the paper's comparative
claims (a label-noise ceiling would sit near 0.9 P@$R$, far above the
observed \statBestRPrec), but absolute values of $R_q$ and recall should
be read with this uncertainty in mind.

\paragraph{Worked-example provenance.}
Several worked examples in the revised prompt paraphrase sampled pairs
(\statNLeakPairs{} pairs: six tuning, four held-out;
Appendix~\ref{app:prompts}). Agreement is not inflated by this overlap: on
the ten overlapping pairs the judge scores \emph{below} its average (90.0\%),
and excluding them entirely leaves held-out agreement at
\statJudgeHeldClean{} ($\kappa=\statJudgeKappaHeldClean$; $n=96$) and
full-sample agreement at \statJudgeAgreementClean{}
($\kappa=\statJudgeKappaClean$; $n=190$), both marginally \emph{above} the
reported headline numbers.

\paragraph{Run-to-run stability.}
The full labeling run is single-pass, so we measured run-to-run judge
variability directly: three additional independent Batch API runs of the
selected configuration on the same \statNHumanGold-pair sample, with
byte-identical requests (the model exposes no seed control). The re-runs
agree pairwise on \statJudgeRetestAgreement{} of pairs on average (Fleiss'
$\kappa = \statJudgeRetestFleiss$) and give identical labels on
\statJudgeRetestUnanimous{} of pairs. Agreement with the human gold ranges
from 92.5\% to 95.0\% across the re-runs, versus \statJudgeAgreement{} for
the pass reported in Table~\ref{tab:judge}; a majority vote of the three
re-runs agrees with the gold on \statJudgeRetestMajorityGold{}, within the
single-run range, so repeated labeling with vote aggregation would not have
measurably improved label quality.

\section{False-Positive Taxonomy: Protocol and Detail}
\label{app:fptax}

\paragraph{Population.}
For each of the \statNEval evaluated queries and each of the two audited
systems
(\S\ref{ssec:anatomy}), we take the system's ten highest-scored paragraphs
whose merged label (main pool $\cup$ extended-pooling delta,
\S\ref{ssec:labeling}) is negative, scanning past interleaved positives so
every query contributes ten: \statFpNPerSys{} placements per system,
deduplicated to \statFpNPairs{} unique (query, paragraph) pairs
(\statFpOverlap{} in both systems' lists). Each unique pair is classified
once by the benchmark's judge model and transport (GPT-5.2 at medium
reasoning effort over the Batch API, \S\ref{ssec:labeling}) under the
presence-bits prompt (Appendix~\ref{app:prompts}), with zero parse failures.
The three bits are judged independently from the paragraph alone; presence
never requires the components to be connected, which is why all-three-present
(1/1/1) paragraphs are still false positives: the relation they express does
not hold between an instance of the type and the anchor entity.
Complementing \S\ref{ssec:anatomy}'s worked example: the best dense model
ranks NVIDIA's own lead paragraph second for the running query ---
``Nvidia Corporation\ldots{} is an American technology company
headquartered in Santa Clara, California'' --- maximal overlap with the
query, no partnership asserted (1/0/1); and pure
anchor-entity background (0/0/1) looks like the same query's navigation
box of NVIDIA products, ranked 13th: ``\ldots{}Omniverse (3D graphics)
Nvidia RTX (ray tracing platform)\ldots'' --- no instance, no relation,
maximal lexical overlap with $e$.

\paragraph{Human gold and judge selection.}
One author labeled \statFpGoldN{} pairs on the three bits, blind-first with
post-commit AI reveal, the same flow as the relevance gold
(\S\ref{ssec:labeling}); the pairs were sampled from the top-ranked false
positives of all \statNModels{} evaluated systems, stratified by system
family and $R_q$ bucket. Classifier selection mirrored
Appendix~\ref{app:agreement}: candidate (model, prompt) configurations were
scored against the same gold. The selected configuration (the labeling
judge's model at medium effort with the final presence prompt) matches the
human eight-cell pattern on \statFpCellAgree{} of pairs (Cohen's
$\kappa=\statFpCellKappa$; per-bit agreement in Table~\ref{tab:fpjudge},
mean per-bit $\kappa=\statFpMeanBitKappa$). Under McNemar's paired exact
test on cell-level correctness it outperforms GPT-5.6-luna with the same prompt
(20 vs.\ 5 discordant pairs, $p=0.0041$) and with that model's best prompt
(20 vs.\ 8, $p=0.0357$). Prompt iteration on documented failure modes
raised exact-cell agreement from 76.0\% to \statFpCellAgree{} (14 fixed, 7
regressed; $p=0.19$, reported as a point estimate at $n=\statFpGoldN$). As
in Appendix~\ref{app:agreement}, selection and validation share the same
\statFpGoldN{} pairs; the final prompt's worked examples are constructed
analogues, and no gold pair appears in any prompt.

\begin{table}[t]
\centering
\small
\setlength{\tabcolsep}{4.5pt}
\begin{tabular}{lrr}
\toprule
Presence bit & \%agree & $\kappa$ \\
\midrule
instance of the type ($t$) & 97.0 & 0.936 \\
relation, any arguments ($r$) & 92.0 & 0.835 \\
anchor entity ($e$) & 94.0 & 0.879 \\
\midrule
exact 8-cell pattern & 83.0 & 0.802 \\
\bottomrule
\end{tabular}
\caption{Presence-bit classifier vs.\ the \statFpGoldN-pair human gold:
per-bit agreement and Cohen's $\kappa$, and exact agreement on the full
8-cell pattern. Mean per-bit $\kappa=\statFpMeanBitKappa$.}
\label{tab:fpjudge}
\end{table}

\paragraph{Prompt ablations.}
Two design choices were ablated on the same gold, at no change to any
headline number. (i)~The instance rule refuses entities named only as cited
sources, authors, or publishers; on the five gold pairs where this guard is
decisive it matches the human label on all five, including the one case
where the cited organizations are genuinely the paragraph's subject, and it
mirrors the relevance judge's own bibliographic-citation trap
(Appendix~\ref{app:prompts}). (ii)~Removing the retrieval-audit framing
sentence (telling the classifier the paragraph is a top-ranked retrieval
result) leaves exact-cell agreement unchanged (\statFpCellAgree,
$\kappa=\statFpCellKappa$) with near-identical per-bit yes-rates, so the
framing does not push answers toward ``present''; it redistributes errors
(relation $\kappa$ 0.835 with framing vs.\ 0.752 without; anchor 0.879
vs.\ 0.959) and is kept for the marginally higher mean per-bit $\kappa$.

\paragraph{Composition by difficulty and rank.}
Table~\ref{tab:fpbucket} splits the union composition by the query's $R_q$
bucket, connecting the error taxonomy to the two regimes of
\S\ref{ssec:regimes}: evidence-sparse queries are topped by anchor-entity
background, evidence-rich queries by fully instantiated near-misses.
Table~\ref{tab:fprank} splits the per-system placements by their raw
first-stage rank.

\begin{table}[t]
\centering
\footnotesize
\setlength{\tabcolsep}{3pt}
\resizebox{\columnwidth}{!}{%
\begin{tabular}{lrrrrrrrrrr}
\toprule
$R_q$ & $n$ & 111 & 101 & 110 & 011 & 100 & 001 & 010 & 000 & $t{\wedge}e$ \\
\midrule
\input{sections/tables/fp_rbucket_rows.tex} 
\bottomrule
\end{tabular}}
\caption[Union composition]{Union composition (\%) by $R_q$ bucket. Cells are
instance/relation/anchor bit triples in the row order of
Table~\ref{tab:fpcells}; $t{\wedge}e$ = both entity slots present
(1/1/1~+~1/0/1). Anchor-entity background (0/0/1) falls from 22.1\% to
9.8\% across the first five buckets while $t{\wedge}e$ rises from 25.5\% to
53.0\%: the two difficulty regimes surface different error types.}
\label{tab:fpbucket}
\end{table}

\begin{table}[t]
\centering
\footnotesize
\setlength{\tabcolsep}{3pt}
\resizebox{\columnwidth}{!}{%
\begin{tabular}{lrrrrrrrrrr}
\toprule
Rank & $n$ & 111 & 101 & 110 & 011 & 100 & 001 & 010 & 000 & $t{\wedge}e$ \\
\midrule
\input{sections/tables/fp_rank_rows.tex} 
\bottomrule
\end{tabular}}
\caption[Composition of placements by raw first-stage rank]{Composition (\%) of the 20{,}580 (pair, system) placements by raw
first-stage rank. Ranks 1--3 hold errors that outscored nearly all
positives. Because negatives are collected by
scanning past interleaved positives, the $>$10 bin exists only where
positives occupy the top ranks, i.e.\ on higher-$R_q$ queries; its richer
composition therefore partly reflects the $R_q$ effect of
Table~\ref{tab:fpbucket}.}
\label{tab:fprank}
\end{table}

\section{Labeling Run}
\label{app:cost}

The full run labeled \statNJudgedMain pooled pairs (plus \statNJudgedDelta
extended-pooling pairs, Appendix~\ref{app:delta}) with GPT-5.2 at medium
reasoning effort through the OpenAI Batch API (24 h completion window), with
zero parse failures. Each query--paragraph pair was judged in its own
request, using the same user-message format as the validation runs of
Appendix~\ref{app:agreement}.

\section{Extended Pooling for High-\texorpdfstring{$R$}{R} Queries}
\label{app:delta}

For \statNHighR queries the depth-500 pool contained more than 500
positives, so P@$R$ could not be computed from pool labels alone. For each
such query we labeled every system's top-$\lceil 1.2\,R \rceil$ band with
the same judge and prompt, recomputed $R$ from the merged labels, and
iterated while $R$ grew; we call this \emph{extended pooling}. This added
\statNJudgedDelta judged pairs (24.1\%
positive) and converged for \statNHighRConverged queries, making P@$R$ exact
for \statNPRExact of the \statNEval evaluated queries. For the remaining
\statNHighRExcluded queries $R$ kept growing --- their dynamic entity types are
instantiated almost everywhere in the corpus (e.g., \texttt{honors\_films\_from} reaching
$R \ge \statRMax$; \texttt{operates\_in}, $R \ge 1{,}989$) --- so their exact
P@$R$ is unknowable at this labeling budget. They are excluded from P@$R$
aggregates only (their labels remain in every depth-capped metric), under a
convergence criterion fixed before evaluation. Merged labels are the single
ground truth everywhere; metrics at depth $\le 500$ are unaffected by
construction, since every system's top-500 was already fully judged.

\section{Full Recall Sweep and Complementarity}
\label{app:recall}

\begin{figure}[t]
  \centering
  \includegraphics[width=\columnwidth]{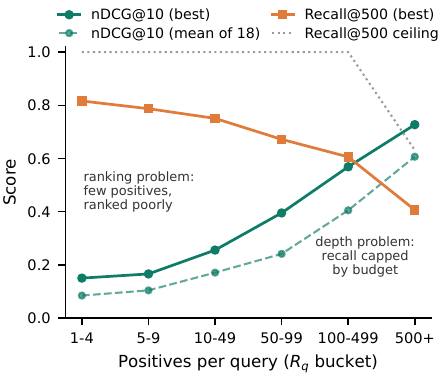}
  \caption{Two difficulty regimes across $R_q$ buckets
  (\S\ref{ssec:regimes}; best system = ColBERTv2; mean over all 18 systems
  dashed). nDCG@10 rises with $R_q$ while Recall@500 falls against its
  ceiling $\min(1, 500/R_q)$ (dotted).}
  \label{fig:difficulty}
\end{figure}

\begin{figure}[t]
  \centering
  \includegraphics[width=\columnwidth]{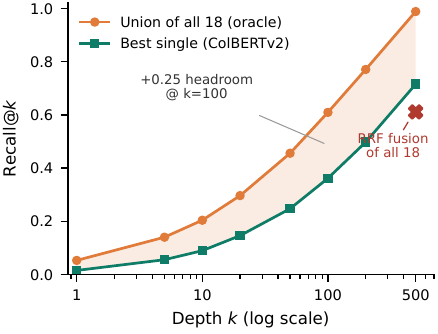}
  \caption{Complementarity headroom: recall@$k$ of the best single system
  vs.\ an oracle over the union of all 18 systems' lists (shaded gap:
  $+0.25$ at $k=100$). Reciprocal-rank fusion of the same 18 lists (cross)
  lands \emph{below} the best single system --- the headroom needs a
  quality-aware, learned combiner (\S\ref{sec:rerank}).}
  \label{fig:oracle}
\end{figure}

\begin{table}[t]
\centering
\footnotesize
\setlength{\tabcolsep}{2.6pt}
\resizebox{\columnwidth}{!}{%
\begin{tabular}{lrrrrrr}
\toprule
Model & R@10 & R@50 & R@100 & R@200 & R@500 & S@10 \\
\midrule
\input{sections/tables/recallk_rows.tex} 
\bottomrule
\end{tabular}}
\caption{Recall@$k$ and Success@10 for all \statNModels systems
(\statNEval queries), sorted by nDCG@10. Full per-query metrics are
included in the release.}
\label{tab:recallk}
\end{table}

Table~\ref{tab:recallk} reports the recall sweep at the evaluated depths;
Figure~\ref{fig:difficulty} plots the regime crossing of
\S\ref{ssec:regimes} across fine-grained $R_q$ buckets; and
Figure~\ref{fig:oracle} shows the union-oracle headroom underlying the
complementarity discussion of \S\ref{sec:rerank}.
In the largest bucket ($R_q \ge 500$) Recall@500 is capped by list depth
itself: a query with more positives than the list is deep bounds recall at
$\min(1, 500/R_q)$ even under perfect ranking --- 0.63 on average over the
bucket (dotted ceiling in Figure~\ref{fig:difficulty}), against an achieved
0.41 for the best system. In every other bucket this ceiling is 1.0, so the
recall decline there reflects genuine retrieval degradation, not arithmetic.

\section{Significance Detail}
\label{app:significance}

\begin{table}[t]
\centering
\footnotesize
\setlength{\tabcolsep}{3.5pt}
\begin{tabular}{lrrrl}
\toprule
System & $\Delta$nDCG@10 & Effect & $p_{\text{Holm}}$ & \\
\midrule
\input{sections/tables/colbert_sig_rows.tex} 
\bottomrule
\end{tabular}
\caption{ColBERTv2 vs.\ each other system on nDCG@10: paired mean difference,
matched-pairs rank-biserial effect size, and Holm-corrected two-sided
Wilcoxon $p$ over \statNEval queries
(*** $p<0.001$, ** $p<0.01$).}
\label{tab:sig}
\end{table}

Table~\ref{tab:sig} details the best system's pairwise comparisons; the full
$18\times18$ matrices for nDCG@10 and P@$R$ are included in the release. On
P@$R$, ColBERTv2 significantly outperforms 16 of 17 systems --- all except
jina-v4-late ($p=1.0$), with which it is statistically tied.

\section{BM25 and SPLADE Reference Scores}
\label{app:sparse}

BM25 and SPLADE, the two corpus-mining retrievers (\S\ref{ssec:corpus}),
were run over the released corpus with the same query sentences as the
evaluated systems. Neither was part of the judged pool, so we report only
nDCG@10, for which their top-10 lists are 94.8\% (BM25) and 99.7\% (SPLADE)
judged; unjudged paragraphs count as non-relevant. BM25 reaches 0.218
nDCG@10, below 13 of the \statNModels evaluated systems, and SPLADE reaches
0.335, below both late-interaction systems (0.375, 0.346) and above the best
dense model (0.316). SPLADE's score is inflated by its role in corpus
selection: every paragraph it ranks highly over Wikipedia is in the corpus
by construction, whereas a dense model loses any highly ranked paragraph
that neither mining retriever surfaced. It should therefore not be read as
evidence that sparse retrieval outperforms dense retrieval on this task.

\section{Reranking Panel and Protocol}
\label{app:rerank}

\paragraph{Panel selection.}
No public leaderboard ranks rerankers the way MTEB/RTEB rank embedding
models: MTEB's ``Reranking'' track scores \emph{embedding} models by cosine
similarity, and RTEB has no reranking track. The panel of
\S\ref{sec:rerank} is therefore criterion-based rather than rank-based:
the strongest available open-weight model from each major reranker family,
chosen so that a shared failure characterizes the \emph{paradigm} rather
than one checkpoint. Table~\ref{tab:rerankers} lists the ten models and
each one's role: two encoder
cross-encoders~\citep{chen2024m3,wang2020minilm} run via Sentence-Transformers~\citep{reimers2019sbert}, four
pointwise LLM scorers covering three
lineages~\citep{zhang2025qwen3embedding,li2025prorank}, two
late-interaction
scorers~\citep{santhanam2022colbertv2,chaffin2025gtemoderncolbert}, and two
listwise
rerankers~\citep{sun2023rankgpt,pradeep2023rankzephyr,wang2025jinareranker}.

\begin{table*}[t]
\centering
\footnotesize
\setlength{\tabcolsep}{3.5pt}
\begin{tabular}{lllrp{9em}}
\toprule
Reranker & HF checkpoint & Class & Params & Role in the panel \\
\midrule
\input{sections/tables/rerankers_rows.tex} 
\bottomrule
\end{tabular}
\caption{The reranker panel. Class: encoder CE = encoder cross-encoder; LLM
pointwise = decoder LLM scoring one (query, passage) pair at a time; late
interaction = token-level MaxSim used as a scorer; LLM listwise = decoder
LLM reading many candidates jointly. Parameter counts are from each
repository's released weights. Licenses: MIT (ColBERTv2, RankZephyr),
CC BY-NC 4.0 (jina-reranker-v3, non-commercial), Apache-2.0 (all others).}
\label{tab:rerankers}
\end{table*}

\paragraph{Pooled scoring and exactness.}
A pointwise reranker's score $s(q,d)$ does not depend on the other
candidates, and the judged pool is exactly the union of the 18 systems'
top-\statPoolDepth lists. Each pointwise reranker therefore scores the pool
once per query (\statNJudgedMain pairs per reranker), and every retriever's
reranked list is its own candidate set sorted by the cached scores, ties
broken by first-stage rank. This is exact --- verified programmatically
against direct reranking of each retriever's list --- and the depth-100
rows of Table~\ref{tab:rerank100} fall out of the same pass. Reranking
permutes only the top-\statPoolDepth, so P@$R$ exactness is untouched: for
$R\le500$ the top-$R$ stays inside the fully labeled pool, and for the
\statNHighRConverged exact queries with $R>500$ the \emph{identity} of the
top-$R$ set --- hence P@$R$ itself --- is invariant, so the reported deltas
are driven entirely by the 968 exact queries with $R\le500$. As a
regression control, an identity scorer run through the full pipeline
reproduces the published first-stage leaderboard exactly. In
Table~\ref{tab:rerank}, ColBERTv2 reranking its own retrieval is a no-op
by construction, which is why that reranker significantly improves 17
rather than 18 systems. Listwise scores are
set-dependent and cannot use the shared cache: the two listwise models run
once per (reranker, retriever) pair at depth 100, their published protocol,
and are compared against the pointwise models' depth-100 results only
(Table~\ref{tab:rerank100}).

\begin{table}[t]
\centering
\small
\setlength{\tabcolsep}{2.4pt}
\begin{tabular}{lrrr}
\toprule
Reranker & P@$R$ ($\Delta$) & nDCG@10 ($\Delta$) & S \\
\midrule
\input{sections/tables/rerank100_rows.tex} 
\bottomrule
\end{tabular}
\caption{Reranking at depth 100 (all systems; $^{L}$ = listwise), the
protocol at which the listwise models are comparable. Columns as in
Table~\ref{tab:rerank}; S = retrievers (of 18) improved significantly on
P@$R$ (Wilcoxon, Holm-corrected). Both listwise models fall in the middle
of the panel.}
\label{tab:rerank100}
\end{table}

\paragraph{Listwise rerankers.}
A listwise reranker reads many candidates in a single prompt and can
compare them against one another before scoring; a pointwise reranker
scores each (query, paragraph) pair in isolation. On \benchname this
comparison brings no measurable benefit: at depth 100,
the protocol the two families share, both listwise models land in the
middle of the pointwise panel on both metrics
(Table~\ref{tab:rerank100}). Judging a paragraph against the rest of
the candidate list thus helps no more than judging it on its own.

\paragraph{Instructions.}
Three panel members expose an instruction slot; the task-instruction
ablation is run on Qwen3-Reranker-8B (the panel's strongest model) and
bge-reranker-v2-gemma (a second lineage). The default variant uses each
model card's stock instruction (for Qwen3, ``Given a web search query,
retrieve relevant passages that answer the query''). The task variant
fills the following template from the query's $(t, r, e)$ decomposition
--- the components that first-stage systems never see:
\begin{quote}\small
Retrieve passages in which an instance of the dynamic entity type
`\{\emph{type}\}' stands in exactly the relation `\{\emph{relation}\}' to
`\{\emph{constant entity}\}'. A passage that names a similar but different
relation, or a different entity, is not relevant.
\end{quote}
This is deliberately the strongest form of the ``just rerank it''
objection: the reranker is told exactly what to match rather than left to
infer it from the query sentence.

\paragraph{Scoring precision.}
Each model is scored by its card's documented rule (a raw logit, a
yes/no log-odds, MaxSim, a per-document cosine); the score scales are
mutually incomparable, which is immaterial for rank-only metrics. Scores
are computed in fp32, for the decoder-LLM scorers as log-odds from the
final hidden state: strictly rank-equivalent to the card-literal bf16
$P(\text{yes})$, whose coarse, saturating values tie the top of a
candidate list and let the stable tie-break silently return the
\emph{retriever's} order, biasing measured gains toward zero. A per-query
health gate (at least 90\% distinct scores in every top 10) verifies
every score cache.

\paragraph{Truncation.}
The document budget is 1{,}024 tokens, which leaves over 99.9\% of
paragraphs untruncated. Two panel members cannot reach it:
ms-marco-MiniLM and ColBERTv2 inherit their BERT backbones' hard 512-token
cap and truncate the longest paragraphs, and RankZephyr's 4{,}096-token
context makes its harness compress each passage to roughly 40\% of its
length. These are properties of the deployed models --- what a
practitioner adopting them would get --- and are reported rather than
patched.

\section{Reproducibility}
\label{app:repro}

\begin{figure}[t]
  \centering
  \includegraphics[width=\columnwidth]{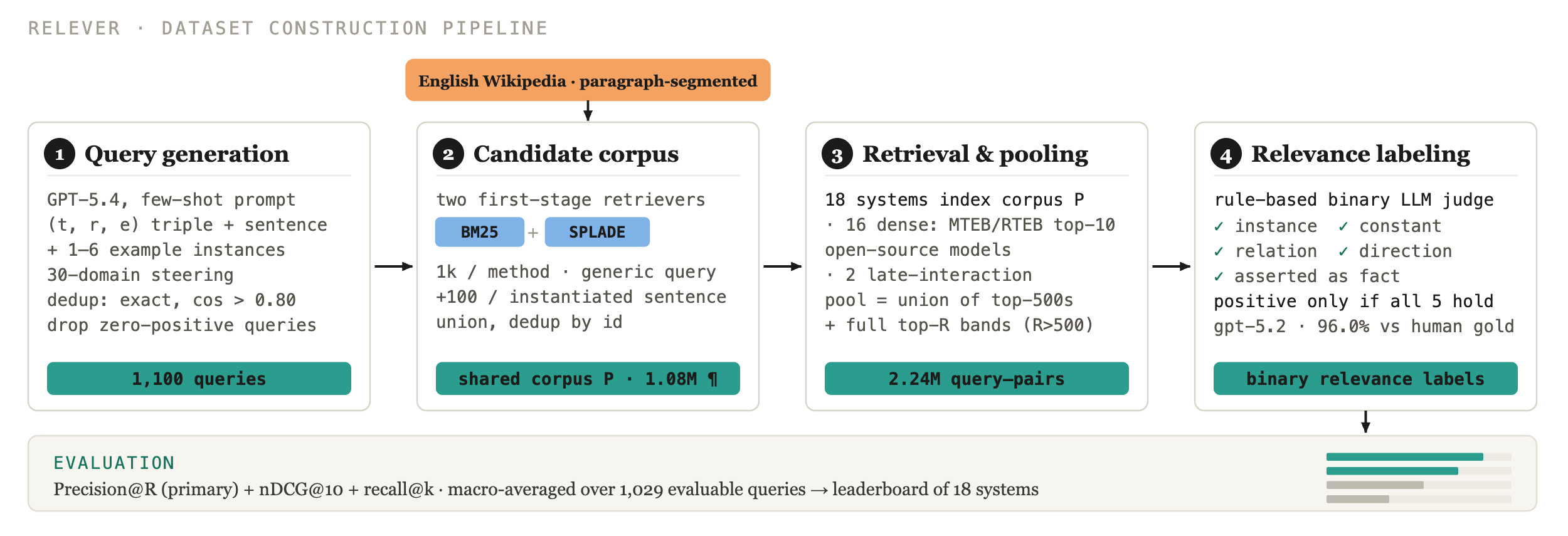}
  \caption{The \benchname construction pipeline (\S\ref{sec:benchmark}):
  steered query generation; a shared \statNCorpusApprox-paragraph corpus
  from BM25 and SPLADE retrieval over English Wikipedia; retrieval by
  \statNModels systems; LLM labeling of the pooled top-\statPoolDepth
  union (\statNJudgedApprox pairs), validated against human annotation.}
  \label{fig:pipeline}
\end{figure}

\paragraph{Corpus.}
Paragraphs come from the \texttt{EmergentMethods/en\_qdrant\_wikipedia}
snapshot of English Wikipedia~\citep{emergentmethods2025wikipedia} (built
from the 2025-08-18 Cirrus dump; article text CC BY-SA 4.0), segmented into
chunks of at most 500 tokens. Each chunk begins with its article title, so
the article's subject is visible to every retriever and to the judge even
when the chunk itself refers to it only by a pronoun. Candidate retrieval used its BM25 and SPLADE
(\texttt{prithivida/Splade\_PP\_en\_v1}) indexes via Qdrant.

\paragraph{Retrieval.}
Corpus embeddings are stored in LanceDB. Dense search is \emph{exact}: a
single streaming GPU pass scores every corpus paragraph against all queries
(cosine over L2-normalized vectors) and keeps per-query top-$k$ heaps; no
approximate index is involved. ColBERTv2 (via PyLate) and
jina-embeddings-v4 (reference implementation) compute exact MaxSim over
token vectors the same way. The two Qwen3-Embedding models were served with
vLLM; all other dense models through Sentence-Transformers (bfloat16;
left-padded tokenization for last-token-pooling models; batch sizes 32--8192
by model size). Hardware: one node with four NVIDIA A100 GPUs.

\paragraph{Evaluation and release.}
The release comprises the queries, the deduplicated corpus paragraphs with
article attribution, the frozen relevance labels, per-query metric tables
for every system and reranker, and the evaluation code. Significance tests
and the difficulty and ranking analyses are recomputed by the released
evaluation code from the released per-query tables; leaderboard values are
their per-query means; and the released labels and evaluation code score new
systems' ranked lists under the identical protocol. The MTEB/RTEB
\statSnapshotDate snapshot used for model selection and rank correlations is
included as archived leaderboard captures with the data release.

\section{Prompts}
\label{app:prompts}

\begin{table*}[t]
\centering
\footnotesize
\begin{tabular}{p{0.15\textwidth}p{0.36\textwidth}p{0.41\textwidth}}
\toprule
Criterion & Positive when & Negative when (e.g.) \\
\midrule
Type instantiation & a concrete, named instance of $t$ appears, including any member not listed in the query & only the category, an aggregate statistic, or an associated non-member (a growers' federation for \emph{coffeehouse chains}) \\
Anchor grounding & $e$ is named, or a category-valued $e$ appears through a member (\emph{smartwatches} for \emph{the wearable devices market}) & only a sub-part or neighbor of $e$ (\emph{the UAE} for \emph{the Middle East}), or $e$ only as background \\
Relational entailment & $r$ is stated, paraphrased, or clearly implied between $x$ and $e$ & the entities merely co-occur; an adjacent relation (competing for \emph{partnered with}); $r$ binds a different pair; co-occurrence only in a citation or infobox \\
Directionality & $r(x, e)$ holds in the queried direction (either way for symmetric relations) & the reverse direction (a report on Chinese car exports for \emph{exports to China}) \\
Epistemic factuality & completed past or currently holding (\emph{partnered with UNDP in 2019}) & planned, hypothetical, negated, ended, or only reported / alleged \\
\bottomrule
\end{tabular}
\caption{Decision criteria the judge applies to each (query, paragraph) pair. Inputs: the query sentence, its decomposition $(t, r, e)$, and the paragraph. A pair is positive only if all five criteria hold; examples are taken from the judging prompt below.}
\label{tab:criteria}
\end{table*}

\paragraph{Query generation.}
The GPT-5.4 generation prompt, abridged: two of its eight few-shot
examples are shown, with the omitted six summarized in place; the
byte-exact prompt is included in the release. \texttt{\{domain\_hint\}} is
replaced per batch with the domain-steering block (\S\ref{ssec:queries}),
\texttt{\{format\_instructions\}} with the JSON output schema, and
\texttt{\{amount\}} with the batch size; long lines are re-wrapped and the
source file's doubled template braces are collapsed for typesetting.

{\scriptsize
\begin{verbatim}
You are generating high-quality abstract binary
relation instances for a structured relation dataset.

The model receives ONLY the output schema.
You must invent every field while following all rules
and learning from the examples below.

====================================================
FEW-SHOT EXAMPLES (FOLLOW THESE PATTERNS)
====================================================

Example 1:
{
  "sentence": "Companies headquartered in Silicon
    Valley.",
  "relation": "headquartered_in",
  "constant_entity": "Silicon Valley",
  "abstract_entity_type": "Companies",
  "abstract_entity_instances":
    ["Google", "Apple", "Netflix"],
  "instantiated_sentences": [
    "Google is headquartered in Silicon Valley.",
    "Apple is headquartered in Silicon Valley.",
    "Netflix is headquartered in Silicon Valley."
  ]
}

Example 2:
{
  "sentence": "Tech firms competing in the smartphone
    market.",
  "relation": "competes_in",
  "constant_entity": "the smartphone market",
  "abstract_entity_type": "Tech Firms",
  "abstract_entity_instances":
    ["Samsung", "Apple", "Xiaomi", "Google"],
  "instantiated_sentences": [
    "Samsung competes in the smartphone market.",
    "Apple competes in the smartphone market.",
    "Xiaomi competes in the smartphone market.",
    "Google competes in the smartphone market."
  ]
}

[Examples 3-8 omitted for space -- football clubs /
 the UEFA Champions League, film directors / the
 Cannes Film Festival, political parties / Brazil,
 monastic orders / Ireland, law firms / the
 International Court of Justice, airlines / Central
 Asia -- same schema; the byte-exact prompt is
 included in the release.]

====================================================
CRITICAL CONSTRAINT: SEMANTIC REUSABILITY
====================================================

The entity pair structure `(y, E1)` must be such that
the entities could reasonably appear together in
*multiple different real-world relations*.

Therefore:
- ACCEPTABLE relations: "located_in", "operates_in",
  "exports_to", "based_in", "serves_in",
  "partnered_with", "collaborates_with",
  "competes_in", "participates_in", "contributes_to",
  "trades_with", etc.
- UNACCEPTABLE relations: "authored_by",
  "created_by", "invented_by", "designed_by",
  "discovered_by", "born_in", or any one-to-one
  factual relations.

Avoid relations that permanently bind two entities
together in only one context.

====================================================
YOUR TASK
====================================================

Generate a coherent and semantically reusable
relation instance, consisting of:
- A binary relation name **relation (R)**
- A constant entity **constant_entity (E1)**
- An abstract entity type **abstract_entity_type (T)**
- A list of several entity instances
  **abstract_entity_instances (y in T)**
- ONE natural-language sentence stating the relation
  between T and E1
- A list of instantiated sentences, one per entity
  instance

Your output must be meaningful, realistic, and
internally consistent.

====================================================
CONSTRUCTION RULES
====================================================

1. **relation (R)**
   - Must be a short, machine-friendly name:
     snake_case, lowercase.

2. **constant_entity (E1)**
   - Must be a real or realistic concept, industry,
     market, organization, region, agreement,
     technology, field, sector, country, etc.

3. **abstract_entity_type (T)**
   - Should be a broad, well-defined class such as:
     "Companies", "Countries", "Organizations",
     "Researchers", "Airlines", "Industries",
     "Tech Firms", "Banks", "Automakers", etc.

4. **abstract_entity_instances (y in T)**
   - Provide 3-8 realistic instances.
   - Must plausibly stand in the relation R with E1.

5. **sentence**
   - ONE single grammatical sentence.
   - MUST explicitly mention both T and E1 in any
     order.
   - MUST NOT include any entity instances.
   - SHORT and factual.

6. **instantiated_sentences**
   - One sentence per entity instance y.
   - MUST apply the relation R between y and E1.
   - MUST be concise and factual.
   - MUST NOT include any other instances.

{domain_hint}
====================================================
OUTPUT FORMAT (ONLY THIS JSON)
====================================================

{format_instructions}

====================================================
BEGIN (GENERATE {amount})
====================================================
\end{verbatim}
}

\paragraph{Domain-steering pool.}
The \texttt{\{domain\_hint\}} block targets one of 30 domains. The full
pool: professional sports and athletic competition; film, television, and
streaming entertainment; music and performing arts; visual arts,
literature, and museums; political parties, elections, and governance;
diplomacy, treaties, and international organizations; military and
defense; law, courts, and criminal justice; religion and faith
communities; higher education and academia; primary and secondary
education; healthcare delivery and hospitals; pharmaceuticals and
biotechnology; agriculture, farming, and food production; journalism and
news media; book publishing and literature; video games and interactive
entertainment; social movements and activism; philanthropy and nonprofit
organizations; tourism and hospitality; architecture, construction, and
real estate; fashion, luxury goods, and design; transportation and
logistics infrastructure; space exploration and astronomy; environmental
conservation and climate policy; energy production and utilities; finance,
banking, and capital markets; manufacturing and heavy industry;
information technology and software; telecommunications and networking.

\paragraph{Deduplication and novelty.}
During synthesis, prompt batches include recently generated dynamic entity types and relations to enforce novelty. Generated candidate queries undergo two-stage deduplication: exact string matching followed by semantic embedding similarity, discarding candidate pairs with cosine similarity $> 0.80$.

\paragraph{Relevance-judging prompt (complete).}
The full system prompt of the final judge (GPT-5.2, medium reasoning
effort), lightly ASCII-normalized for typesetting; the byte-exact prompt
is included in the release. Each judged paragraph is then presented in a user
message of the form \texttt{===INPUT=== Sentence / Abstract Entity Type /
Constant Entity / Relation / Paragraph ===OUTPUT===}.

{\scriptsize
\begin{verbatim}
You are a **binary classifier**. Decide whether a
PARAGRAPH provides evidence that an **instance of an
Abstract Entity Type** stands in an **exact Relation**
to a **Constant Entity**. The output feeds a
high-precision retrieval system, so do not guess: if
the evidence is not clearly in the paragraph, answer
`false`.

**Inputs**
- **Abstract Entity Type** -- a class (e.g.
  "Universities", "Energy companies", "Airlines").
  Satisfied only by a *concrete, named instance* of
  that class (e.g. "Harvard", "Equinor", "Singapore
  Airlines") -- never by the bare category, an
  industry-wide statistic, or by a supplier / customer
  / regulator / parent / subsidiary / product /
  executive merely *associated with* such firms.
- **Constant Entity** -- one specific entity (e.g.
  "the Fulbright Program", "the Asia-Pacific region").
- **Relation** -- the exact relationship that must
  hold (e.g. "invests_in", "serves_region",
  "exports_to").
- **Sentence** -- the templated query combining the
  three.

**Answer `true` only if ALL of these hold, judged from
the paragraph ALONE (never use outside knowledge):**
1. a concrete instance of the abstract entity type is
   named, **and**
2. the **exact** relation is stated or unambiguously
   implied, **and**
3. that relation links **that instance to the given
   constant entity** -- not to some other entity.

A relation that genuinely happened or currently holds
counts. A relation that is only **planned, proposed,
conditional, hypothetical, negated, terminated, or
exited** does NOT count -> `false`.

**Return `false` -- common traps (most paragraphs fail
here):**
- **Not a valid instance** -- the named entity is a
  supplier, customer, regulator, trade body, parent,
  subsidiary, product, or person *associated with* the
  type, not a member of it (a coffee "growers'
  federation" is not a *coffeehouse chain*; an
  executive is not the *bank*). Also `false` when only
  the category or an aggregate statistic appears with
  no instance named ("several carriers...", "32% of
  global exports").
- **Right entities, no asserted link** -- the instance
  and the constant entity both appear, but the
  paragraph never asserts the relation *between them*;
  they merely co-occur. Knowing they are related in
  reality is NOT evidence.
- **Relation binds the wrong pair** -- the relation is
  real but connects the instance to a *different*
  object, or connects the constant entity to a
  *different*, non-instance entity.
- **Near-but-wrong relation** -- match the *specific*
  relation; adjacent ones are distinct. Regulatory /
  compliance engagement, having an office or HQ,
  competing, partnering, exiting, or sourcing are each
  different (an automaker filing comments with EU
  regulators is NOT "exports_to" the EU; a firm with
  "an office in India" is NOT "sells_in" India).
- **Wrong direction** -- for directional relations
  "A exports_to B" != "B exports to A" (a report on
  *Chinese* car exports is not a miner *exporting to*
  China). For genuinely symmetric relations
  (collaborates_with, partners_with) direction does
  not matter.
- **Scope mismatch on the constant entity** -- a
  *sub-part* or a *neighbor* of the constant entity is
  not the constant entity (CE = "the Middle East": a
  paragraph only about "the UAE", or about "North
  Africa", is `false`); and the constant entity
  appearing only as **background / geographic
  setting**, with no relation, is `false`.
- **Not asserted as fact** -- reported / alleged /
  rumored, attributed marketing or quotes, denied or
  disputed claims, metaphor, or illustrative "for
  example" mentions -> `false`.
- **Co-occurrence noise** -- the instance and the
  constant entity appear together only inside a
  citation, reference list, navigation box, or article
  title -> `false`.
- **Planted-verb distractors** -- a paragraph may
  splice the relation's exact words while pointing
  them at the wrong object ("Singapore Airlines
  *serves region* the South Atlantic ... the
  Asia-Pacific region [appears] only in industry
  comparisons"). Verify the relation's actual
  arguments, not the surface verb.

**Return `true` even when (do NOT over-reject):**
- the relation is **paraphrased** ("allocates
  substantial financial resources to" satisfies
  "invests_in") or **clearly implied** by context
  ("one of Y Combinator's most successful investments"
  implies the accelerator invested in that startup);
- the instance is **any** member of the abstract type
  -- including one not listed in the query and not
  famous;
- the relation is a **completed past** event
  ("partnered with UNDP in 2019");
- the constant entity is referred to by its clear
  **constituents** ("U.S. and Canadian" regulators for
  "North America").

**Generous matching -- these SATISFY the criteria (the
system needs real positives; do NOT over-reject):**
- **Abstract / category Constant Entity** -- when the
  Constant Entity is itself a *class, market, sector,
  industry, field of study, or type of place* (e.g.
  "the commercial aviation industry", "the wearable
  devices market", "the clean energy sector",
  "medieval studies", "downtown office districts",
  "inclusive classrooms", "author readings"), treat it
  as **present** whenever the paragraph names a
  concrete *member, product, sub-field, or example* of
  it that the relation targets -- exactly as the
  Abstract Entity Type is satisfied by an instance.
  "single-aisle airliner / civil-aviation engines" ARE
  the commercial aviation industry; "activity trackers
  / smartwatches" ARE the wearable devices market;
  "carbon-capture / clean-energy startups" ARE the
  clean energy sector; "medieval civilizations /
  medieval Islamic studies" ARE medieval studies;
  "Downtown Norfolk" IS a downtown office district.
  (This does NOT loosen the geographic trap: a
  *specific, extensive, named* Constant Entity is
  still not satisfied by a strictly narrower part --
  "the UAE" is not "the Middle East".)
- **Relation by function / paraphrase** -- the
  relation's *substance* counts even without its exact
  verb: "provides / adds data access to SAP" =>
  integrates_with SAP; "manages the building's
  leasable office space" (building in a downtown
  district) => manages_assets_in downtown office
  districts; "designs and produces engines for civil
  aviation" => supplies_to the commercial aviation
  industry; "AEW Collision is exclusively broadcast on
  TNT" => broadcasts_on TNT; "sells the Apple Watch /
  activity trackers" => competes_in the wearable
  devices market; "released hydrogen fuel-cell patents
  and sells the Mirai" => invests_in hydrogen fuel
  technology; "provided $80M in capital to a
  carbon-capture startup" => invests_in the clean
  energy sector; "a festival at the bookstore that
  hosted authors X, Y" => the bookstore hosts author
  readings.
- **Any named member counts, not just the article's
  subject** -- a qualifying instance named *anywhere*
  in the paragraph satisfies the type, even when the
  paragraph is about a different entity (wrestlers
  named in a booked match within a manager's bio;
  brands named in a programming schedule or product
  directory). A division, program, fund, or venture
  that *functions* as a member counts (a school's
  special-education program is a special-education
  service; an investment fund / vehicle is a
  venture-capital firm).

**Sharper FALSE trap -- distinguish a bibliographic
citation from a content list:**
- A **reference / bibliography / citation list** --
  entries carrying author, year, work title,
  publisher, "Archived from the original", "Retrieved
  <date>", ISBN / ISSN / DOI / OCLC -- is `false` when
  the instance and the Constant Entity co-occur **only
  inside such a citation** (e.g. a cited program title
  "Program of the Association's 133rd Annual Meeting
  ... Chicago, Illinois (PDF)"): a meeting merely
  *cited* in a bibliography is not the paragraph
  asserting the relation. (A named instance is still
  required -- a generic category description with no
  named member remains `false`.)
- BUT a **content list or data table** that states
  facts in its rows (a product / property directory
  "Marriott's Bali Nusa Dua ... Bali, Indonesia", a
  broadcaster's programming schedule) is NOT a
  citation and CAN be `true`.

**Lexical match is NOT a relation (bounds the generous
rules above):**
- A category word appearing only *inside a brand or
  product name* is not evidence: "Horizon **Organic**"
  does NOT show the company *sells in the organic food
  sector*; "Pacific **Aerospace**" alone does not
  establish a relation to aerospace. The relation must
  be asserted toward the category itself, not merely
  share a word with it.
- A manufacturer / brand / product named only as a
  **descriptor in an infobox, specification, fleet
  list, or navigation / brand box** is co-occurrence,
  not an asserted relation: "the airline operates 13
  **Boeing** 777 freighters" does NOT show *Boeing
  supplies_to the airline* (the airline owns/operates
  them; no supply transaction is asserted); an infobox
  merely listing a subsidiary brand does not assert a
  market relation.
- A concrete **named** member is still required -- a
  generic description of the category with no named
  instance remains `false`.

**Output** -- return ONLY the JSON object, with no
explanation or extra text:
{"evidences_relation": <true|false>}
\end{verbatim}
}

\paragraph{Provenance of the judging prompt's worked examples.}
Unlike the presence-bits prompt below, whose worked examples are
constructed analogues, several of the relevance prompt's worked examples
paraphrase paragraphs from the \statNHumanGold-pair validation sample
(they were written during the tuning-half error analysis,
\S\ref{ssec:labeling}): \statNLeakPairs{} sampled pairs, six in the tuning
half and four in the held-out half, share source content with a prompt
example. Appendix~\ref{app:agreement} reports agreement with these pairs
excluded; the exclusion does not lower any estimate.

\paragraph{False-positive presence-bits prompt (abridged).}
The error-analysis classifier (\S\ref{ssec:anatomy},
Appendix~\ref{app:fptax}) reuses the relevance judge's transport and input
format with the system prompt below. The framing and the three question
definitions are verbatim; the query-component glossary and the worked
micro-examples (constructed analogues; no gold pair appears in the prompt)
are summarized in brackets. The byte-exact prompt is included in the
release (Appendix~\ref{app:repro}).

{\scriptsize
\begin{verbatim}
You are auditing the top-ranked results of retrieval
systems on a relation-evidence benchmark. A retrieval
system returned the PARAGRAPH below among its top
results for the QUERY. Answer three INDEPENDENT
yes/no presence questions about the paragraph.

[glossary of the query components T / r / e and the
templated Sentence omitted]

**PRESENCE, not evidence.** Each question asks only
whether a component APPEARS in the paragraph. A
paragraph can be completely unrelated to what the
query claims and still answer yes on all three,
because presence never requires the components to be
connected to each other. Never make one answer depend
on another, and never judge whether the paragraph
supports the query.

**The three questions -- judge each from the
paragraph ALONE (never use outside knowledge):**

1. **instance_present** -- does the paragraph contain
a concrete, named instance of T? COUNTS: an entity
carrying the type's label; an entity shown performing
the type's defining function even without the label
(a person the text says wrote and ran a TV series is
an instance of *Showrunners*); the named owner or
operator of the type's characteristic asset (the
company that owns a major gas pipeline is an instance
of *Pipeline Operators*); a closely related subtype
(a motel chain for *Hotel Chains*). DOES NOT COUNT:
the bare category word; aggregate statistics ("over
400 firms"); a placeholder or example name in
formatting instructions ("entries such as XYZ Corp");
an entity named ONLY as a cited source, author, or
publisher -- being cited shows nothing in-type about
it, however in-type its name sounds; an entity merely
associated with the type (its regulator, parent, or
product) with nothing in-type shown.

2. **relation_present** -- is the relation's core
action or state ACTUALLY EXPRESSED somewhere in the
paragraph -- performed, held, or completed by someone
-- in its characteristic shape but NOT necessarily
with the query's arguments? Drop only the query-side
binding: "the film, written by Nora Ephron" satisfies
*wrote_films_for* (no "for" argument needed);
"operates stores across three provinces" satisfies
*operates_in* (some locative is needed -- operating
ships is not operating IN anywhere); "the port
tranships containers" satisfies *handles_cargo_from*.
Substance-preserving paraphrase counts; past or
completed acts count; a stated role or designed
function of a specific entity counts (an "Arctic
patrol vessel" expresses patrolling the Arctic); a
verb phrase describing an actual act counts even
inside a cited headline ("Toyota Opens Kentucky
Plant" expresses opening a plant). THESE GUARDS
OVERRIDE EVERYTHING ABOVE -- answer no when the only
match is: a different or adjacent action, or the same
verb aimed at a different characteristic object
(coordinating budgets is not coordinating
governance); ability, permission, intention, or
negation ("may perform", "considers entering", "has
no operations in the region"); definitional or legal
boilerplate about the concept with nobody doing it
("all contributions become the licensor's property"
defines terms -- nobody contributes); a verbless
heading, list title, ranking name, or statistic
("List of banks in the United Kingdom", "ranked
ninth in attendance" express no act).

3. **constant_present** -- does the paragraph refer
to e, even as pure background? Exact wording is NOT
required. COUNTS: close synonyms ("cardiac surgery"
for *heart surgery*); near-equivalent terms ("wind
farms" for *the wind energy sector*); a named member,
product, or example of a category-valued e ("heavy
trucks" for *the commercial vehicle industry*); a
contextual instantiation whose qualifier the context
supports (plain "hospitals" in a
national-health-service passage for *public
hospitals*); e's name inside a proper noun when the
content is genuinely about e (the "Clean Air Act"
refers to air-quality regulation; an airline flying
jets refers to *the aviation sector*). DOES NOT
COUNT: a single sub-part or member standing alone for
a named whole (a UK headquarters does not make
*Europe* present; "the UAE" is not *the Middle
East*) -- only constituents jointly standing in for
the whole count ("U.S. and Canadian regulators" for
*North America*); a qualified e whose qualifier the
context does not fit ("jazz festivals" discussed
apart from Montreal is not *Montreal jazz
festivals*).

[four worked micro-examples for "Technology companies
partnered with NVIDIA." and two cross-domain examples
omitted, e.g. "Intel competes with NVIDIA in the GPU
market." -> {"instance_present": true,
"relation_present": false, "constant_present": true}
(competing is a different relation)]

**Output** -- return ONLY this JSON object, with no
explanation or extra text:
{"instance_present": true|false, "relation_present":
true|false, "constant_present": true|false}
\end{verbatim}
}

%% file: sections/tables/models_rows.tex
ColBERTv2 & \texttt{colbert-ir/colbertv2.0} & late-int. & 0.11B & 308 & --- & MIT \\
jina-v4 (late) & \texttt{jinaai/jina-embeddings-v4} & late-int. & 3.9B & --- & --- & CC BY-NC 4.0 \\
ICT-Querit-v1 & \texttt{ICT-TIME-and-Querit/ICT-TIME-and-Querit-embedding-v1} & dense & 4B & 34 & 19 & unverified \\
Qwen3-Emb-8B & \texttt{Qwen/Qwen3-Embedding-8B} & dense & 8B & 4 & 11 & Apache-2.0 \\
Qwen3-Emb-4B & \texttt{Qwen/Qwen3-Embedding-4B} & dense & 4B & 6 & 178 & Apache-2.0 \\
jina-v5-omni-small & \texttt{jinaai/jina-embeddings-v5-omni-small} & dense & 1.6B & 11 & 21 & CC BY-NC 4.0 \\
MoD-Embedding & \texttt{bflhc/MoD-Embedding} & dense & 4B & --- & 9 & Apache-2.0 \\
Octen-4B & \texttt{Octen/Octen-Embedding-4B} & dense & 4B & --- & 6 & Apache-2.0 \\
jasper-en-vl-v1 & \texttt{NovaSearch/jasper\_en\_vision\_language\_v1} & dense & 1.6B & 13 & 101 & non-commercial \\
Jasper-TC-600M & \texttt{infgrad/Jasper-Token-Compression-600M} & dense & 0.6B & \textbf{1} & 156 & Apache-2.0 \\
Octen-8B & \texttt{Octen/Octen-Embedding-8B} & dense & 8B & 147 & \textbf{1} & Apache-2.0 \\
Octen-0.6B & \texttt{Octen/Octen-Embedding-0.6B} & dense & 0.6B & --- & 17 & Apache-2.0 \\
F2LLM-v2-8B & \texttt{codefuse-ai/F2LLM-v2-8B} & dense & 8B & 9 & 15 & Apache-2.0 \\
F2LLM-v2-4B & \texttt{codefuse-ai/F2LLM-v2-4B} & dense & 4B & 14 & 18 & Apache-2.0 \\
F2LLM-v2-14B & \texttt{codefuse-ai/F2LLM-v2-14B} & dense & 14B & 10 & 12 & Apache-2.0 \\
QZhou-Embedding & \texttt{Kingsoft-LLM/QZhou-Embedding} & dense & 7B & 2 & --- & Apache-2.0 \\
LGAI-Emb-Preview & \texttt{annamodels/LGAI-Embedding-Preview} & dense & 7B & 5 & --- & CC BY-NC 4.0 \\
jina-v5-text-small & \texttt{jinaai/jina-embeddings-v5-text-small} & dense & 0.6B & 11 & 21 & CC BY-NC 4.0 \\

%% file: sections/tables/rteb_per_dataset_rows.tex
CUREv1 & 12 & $+0.63$ & 0.029 & 0.41 \\
LegalSummarization & 13 & $+0.46$ & 0.112 & 1.00 \\
AILAStatutes & 14 & $+0.19$ & 0.522 & 1.00 \\
HumanEvalRetrieval & 11 & $+0.16$ & 0.649 & 1.00 \\
MBPPRetrieval & 11 & $+0.08$ & 0.811 & 1.00 \\
FinQARetrieval & 11 & $+0.05$ & 0.873 & 1.00 \\
FreshStackRetrieval & 11 & $+0.02$ & 0.958 & 1.00 \\
AILACasedocs & 13 & $-0.03$ & 0.929 & 1.00 \\
HC3FinanceRetrieval & 11 & $-0.25$ & 0.466 & 1.00 \\
FinanceBenchRetrieval & 11 & $-0.25$ & 0.466 & 1.00 \\
AppsRetrieval & 13 & $-0.27$ & 0.368 & 1.00 \\
DS1000Retrieval & 11 & $-0.27$ & 0.416 & 1.00 \\
ChatDoctorRetrieval & 11 & $-0.41$ & 0.210 & 1.00 \\
WikiSQLRetrieval & 11 & $-0.49$ & 0.124 & 1.00 \\

%% file: sections/tables/fp_rbucket_rows.tex
1--4 & 2{,}095 & 12.7 & 12.8 & 17.6 & 12.8 & 10.8 & 22.1 & 5.9 & 5.3 & 25.5 \\
5--9 & 1{,}478 & 13.7 & 18.7 & 17.6 & 12.2 & 8.8 & 19.1 & 4.1 & 5.9 & 32.3 \\
10--49 & 4{,}793 & 20.3 & 19.3 & 15.1 & 14.3 & 8.3 & 15.9 & 3.2 & 3.6 & 39.6 \\
50--99 & 2{,}844 & 28.1 & 19.3 & 14.2 & 14.0 & 6.8 & 12.9 & 2.9 & 1.9 & 47.4 \\
100--499 & 5{,}021 & 33.1 & 19.8 & 13.3 & 14.3 & 6.4 & 9.8 & 1.8 & 1.4 & 53.0 \\
500+ & 1{,}079 & 34.3 & 18.5 & 8.9 & 17.3 & 2.9 & 16.1 & 1.4 & 0.6 & 52.8 \\

%% file: sections/tables/fp_rank_rows.tex
1--3 & 3{,}904 & 24.4 & 16.7 & 14.0 & 17.0 & 6.8 & 14.9 & 3.4 & 2.8 & 41.1 \\
4--10 & 10{,}096 & 21.7 & 18.1 & 14.8 & 14.6 & 7.9 & 16.0 & 3.2 & 3.6 & 39.9 \\
$>$10 & 6{,}580 & 31.6 & 20.3 & 13.2 & 13.2 & 5.6 & 12.4 & 2.1 & 1.5 & 51.9 \\

%% file: sections/tables/recallk_rows.tex
ColBERTv2 & 0.086 & 0.235 & 0.339 & 0.473 & 0.687 & 0.795 \\
jina-v4 (late) & \textbf{0.090} & \textbf{0.248} & \textbf{0.362} & \textbf{0.498} & \textbf{0.716} & \textbf{0.813} \\
ICT-Querit-v1 & 0.068 & 0.184 & 0.267 & 0.383 & 0.577 & 0.747 \\
Qwen3-Emb-8B & 0.066 & 0.183 & 0.272 & 0.388 & 0.582 & 0.719 \\
Qwen3-Emb-4B & 0.064 & 0.167 & 0.241 & 0.347 & 0.534 & 0.711 \\
jina-v5-omni-small & 0.060 & 0.164 & 0.246 & 0.352 & 0.539 & 0.692 \\
MoD-Embedding & 0.062 & 0.165 & 0.242 & 0.350 & 0.539 & 0.697 \\
Octen-4B & 0.062 & 0.167 & 0.251 & 0.362 & 0.550 & 0.705 \\
jasper-en-vl-v1 & 0.059 & 0.169 & 0.253 & 0.373 & 0.577 & 0.695 \\
Jasper-TC-600M & 0.053 & 0.144 & 0.213 & 0.316 & 0.500 & 0.667 \\
Octen-8B & 0.054 & 0.166 & 0.247 & 0.360 & 0.549 & 0.672 \\
Octen-0.6B & 0.054 & 0.143 & 0.211 & 0.305 & 0.481 & 0.661 \\
F2LLM-v2-8B & 0.043 & 0.125 & 0.189 & 0.280 & 0.444 & 0.604 \\
F2LLM-v2-4B & 0.044 & 0.122 & 0.182 & 0.271 & 0.429 & 0.592 \\
F2LLM-v2-14B & 0.046 & 0.128 & 0.189 & 0.285 & 0.454 & 0.597 \\
QZhou-Embedding & 0.036 & 0.103 & 0.160 & 0.234 & 0.369 & 0.598 \\
LGAI-Emb-Preview & 0.040 & 0.131 & 0.202 & 0.311 & 0.492 & 0.597 \\
jina-v5-text-small & 0.022 & 0.066 & 0.103 & 0.159 & 0.265 & 0.370 \\

%% file: sections/tables/colbert_sig_rows.tex
jina-v5-text-small & +0.266 & +0.89 & $<10^{-4}$ & *** \\
LGAI-Emb-Preview & +0.188 & +0.84 & $<10^{-4}$ & *** \\
QZhou-Embedding & +0.170 & +0.74 & $<10^{-4}$ & *** \\
F2LLM-v2-14B & +0.159 & +0.72 & $<10^{-4}$ & *** \\
F2LLM-v2-4B & +0.158 & +0.72 & $<10^{-4}$ & *** \\
F2LLM-v2-8B & +0.149 & +0.69 & $<10^{-4}$ & *** \\
Octen-0.6B & +0.128 & +0.65 & $<10^{-4}$ & *** \\
Octen-8B & +0.124 & +0.62 & $<10^{-4}$ & *** \\
Jasper-TC-600M & +0.123 & +0.65 & $<10^{-4}$ & *** \\
jasper-en-vl-v1 & +0.105 & +0.55 & $<10^{-4}$ & *** \\
Octen-4B & +0.104 & +0.55 & $<10^{-4}$ & *** \\
MoD-Embedding & +0.095 & +0.50 & $<10^{-4}$ & *** \\
jina-v5-omni-small & +0.087 & +0.47 & $<10^{-4}$ & *** \\
Qwen3-Emb-4B & +0.077 & +0.42 & $<10^{-4}$ & *** \\
Qwen3-Emb-8B & +0.071 & +0.38 & $<10^{-4}$ & *** \\
ICT-Querit-v1 & +0.059 & +0.34 & $<10^{-4}$ & *** \\
jina-v4 (late) & +0.029 & +0.15 & 0.00184 & ** \\

%% file: sections/tables/rerankers_rows.tex
ms-marco-MiniLM & \texttt{cross-encoder/ms-marco-MiniLM-L-12-v2} & encoder CE & 33M & efficiency anchor; hard 512-token input cap \\
bge-v2-m3 & \texttt{BAAI/bge-reranker-v2-m3} & encoder CE & 568M & most-used open cross-encoder baseline \\
mxbai-large-v2 & \texttt{mixedbread-ai/mxbai-rerank-large-v2} & LLM pointwise & 1.5B & RL-trained (ProRank recipe), Qwen2 backbone \\
Qwen3-4B & \texttt{Qwen/Qwen3-Reranker-4B} & LLM pointwise & 4.0B & mid size of the strongest open family: isolates scale \\
Qwen3-8B & \texttt{Qwen/Qwen3-Reranker-8B} & LLM pointwise & 8.2B & scale ceiling of the panel; instruction slot \\
bge-v2-gemma & \texttt{BAAI/bge-reranker-v2-gemma} & LLM pointwise & 2.5B & Gemma lineage: separates family from scale \\
ColBERTv2 & \texttt{colbert-ir/colbertv2.0} & late interaction & 110M & token-level MaxSim as scorer; 512-token cap \\
GTE-ModernColBERT & \texttt{lightonai/GTE-ModernColBERT-v1} & late interaction & 149M & ModernBERT backbone: full paragraphs, no truncation \\
RankZephyr & \texttt{castorini/rank\_zephyr\_7b\_v1\_full} & LLM listwise & 7.2B & canonical RankGPT-style permutation generator \\
jina-reranker-v3 & \texttt{jinaai/jina-reranker-v3} & LLM listwise & 0.6B & cross-candidate attention in one forward pass \\

%% file: sections/tables/rerank100_rows.tex
none (first stage) & 0.170 & 0.259 & --- \\
\midrule
Qwen3-8B\,$+$\,instr. & \textbf{0.218\,{\scriptsize(+0.048)}} & \textbf{0.455\,{\scriptsize(+0.196)}} & 18 \\
Qwen3-8B & 0.205\,{\scriptsize(+0.034)} & 0.377\,{\scriptsize(+0.118)} & 18 \\
Qwen3-4B & 0.197\,{\scriptsize(+0.027)} & 0.378\,{\scriptsize(+0.119)} & 18 \\
ms-marco-MiniLM & 0.197\,{\scriptsize(+0.027)} & 0.386\,{\scriptsize(+0.127)} & 18 \\
bge-v2-gemma & 0.196\,{\scriptsize(+0.025)} & 0.361\,{\scriptsize(+0.101)} & 18 \\
GTE-ModernColBERT & 0.194\,{\scriptsize(+0.024)} & 0.345\,{\scriptsize(+0.086)} & 18 \\
bge-v2-m3 & 0.194\,{\scriptsize(+0.024)} & 0.370\,{\scriptsize(+0.110)} & 18 \\
RankZephyr$^{L}$ & 0.194\,{\scriptsize(+0.023)} & 0.407\,{\scriptsize(+0.147)} & 18 \\
jina-reranker-v3$^{L}$ & 0.193\,{\scriptsize(+0.023)} & 0.356\,{\scriptsize(+0.097)} & 18 \\
bge-v2-gemma\,$+$\,instr. & 0.192\,{\scriptsize(+0.021)} & 0.347\,{\scriptsize(+0.088)} & 18 \\
ColBERTv2 & 0.191\,{\scriptsize(+0.021)} & 0.355\,{\scriptsize(+0.096)} & 17 \\
mxbai-large-v2 & 0.184\,{\scriptsize(+0.013)} & 0.279\,{\scriptsize(+0.020)} & 18 \\